\documentclass[acmtog,nonacm]{acmart}
\AtBeginDocument{%
  }

\usepackage{pifont}  
\usepackage{multirow}  
\usepackage{algorithm}
\usepackage{algpseudocode}  
\usepackage{colortbl}  
\usepackage{subcaption}  

\definecolor{my1}{rgb}{1.0,0.69804,0.69804}
\definecolor{my2}{rgb}{1.0,0.85098,0.69804}
\definecolor{my3}{rgb}{1.0,1.0,0.69804}
\definecolor{my4}{rgb}{0.61,0.76,1.00}

\begin{document}

\title{VoxWeave: Watertight Mesh Reconstruction via Differentiable Parametric Surfaces}


\author{Dongdong Bai}
\orcid{0009-0003-3151-1882}
\email{bdd\_march@163.com}
\affiliation{%
  \institution{Beijing Institute of Technology}
  \state{Beijing}
  \country{China}}

\author{Tiantian Liu}
\email{ltt1598@gmail.com}
\orcid{0000-0002-5614-1588}
\affiliation{%
  \institution{Independent Researcher}
  \state{Beijing}
  \country{China}}

\author{Junyu Liu}
\email{endy\_liu\_noonell@163.com}
\orcid{0009-0004-5747-4300}
\affiliation{%
  \institution{Beijing Institute of Technology}
  \state{Beijing}
  \country{China}}

\author{Jupeng Luo}
\email{luojp@bit.edu.cn}
\orcid{0009-0004-6205-5346}
\affiliation{%
  \institution{Beijing Institute of Technology}
  \state{Beijing}
  \country{China}}

\author{Chang Liu}
\email{liuchang\_kpf@bit.edu.cn}
\orcid{0000-0002-1431-7012}
\affiliation{%
  \institution{Beijing Institute of Technology}
  \state{Beijing}
  \country{China}}

\author{Tianyu Huang}
\correspondingauthor
\email{huangtianyu@bit.edu.cn}
\orcid{0000-0003-2307-2261}
\affiliation{%
  \institution{Beijing Institute of Technology}
  \state{Beijing}
  \country{China}}


\begin{abstract}
  Reconstructing watertight meshes from multi-view images is essential for downstream tasks such as physical simulation, 3D printing, and industrial design. Despite substantial recent advances in 3D reconstruction, the reliable recovery of watertight meshes remains challenging. Most existing methods optimize learnable scene representations by minimizing differentiable losses. However, watertightness is inherently a discrete topological property that cannot be rigorously enforced by gradient-based data-driven optimization alone. To address this limitation, we present VoxWeave, a novel approach for modeling and reconstructing watertight meshes from multi-view images. VoxWeave uses a hybrid scene representation that combines the grid-aligned connectivity of occupied voxels with the local geometric expressiveness of B{\'e}zier patches. It outputs high-quality watertight meshes through a two-stage training pipeline, in which a rule-based conversion module bridges the two stages. We demonstrate that our method produces watertight meshes for all test objects, whereas no baseline method achieves. Our method also trains substantially faster and achieves reconstruction quality competitive with or superior to that of the baselines. The resulting meshes can be used directly in downstream simulation and fabrication workflows. 
\end{abstract}




\begin{teaserfigure}
  \includegraphics[width=\textwidth]{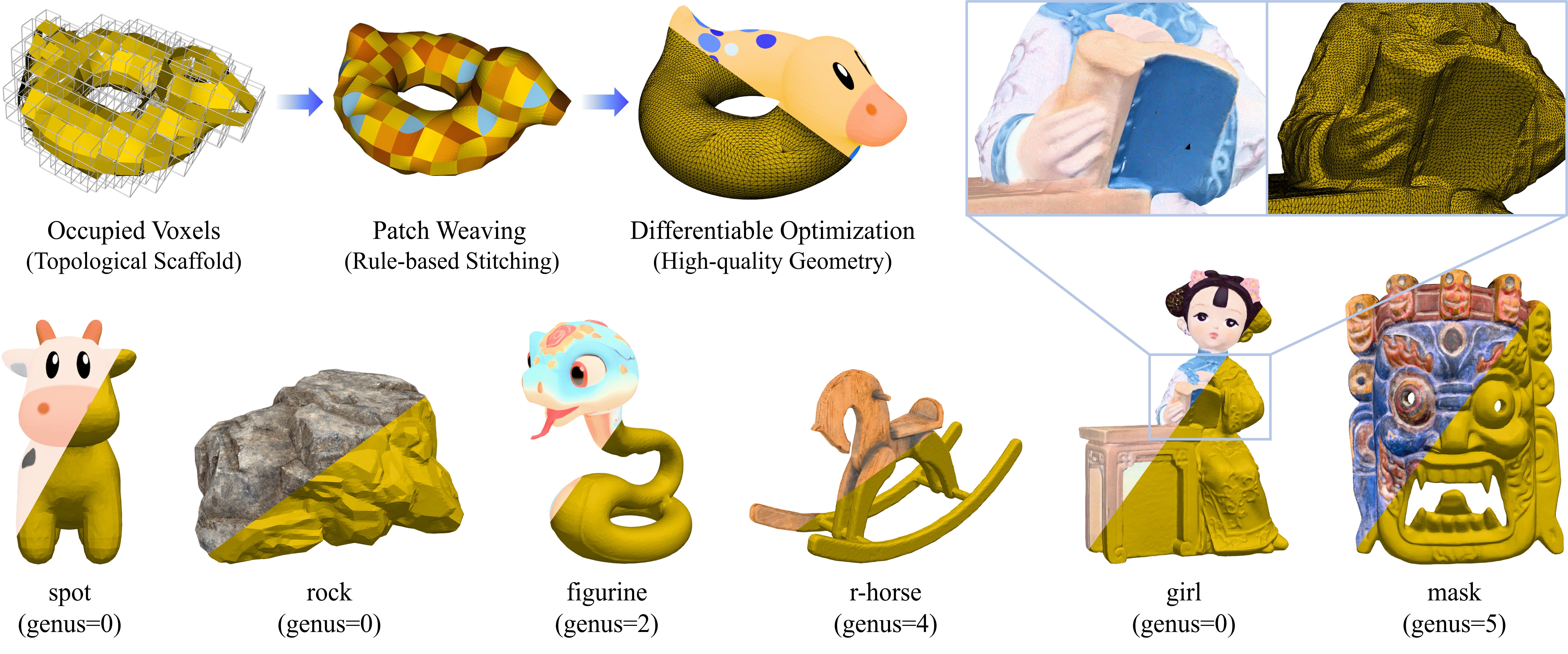}  
  \caption{Our method, \textit{VoxWeave}, combines grid-aligned occupied voxels with differentiable B{\'e}zier patches for watertight mesh reconstruction from multi-view images. Our key idea is to decouple topology construction from geometric refinement: watertightness is established through explicit rules before data-driven stage-2 optimization begins. To simplify patch-stitching operations, we instantiate exactly one B{\'e}zier patch per occupied voxel.}
\end{teaserfigure}

\maketitle

\begin{figure*}[t]
\includegraphics[width=\textwidth]{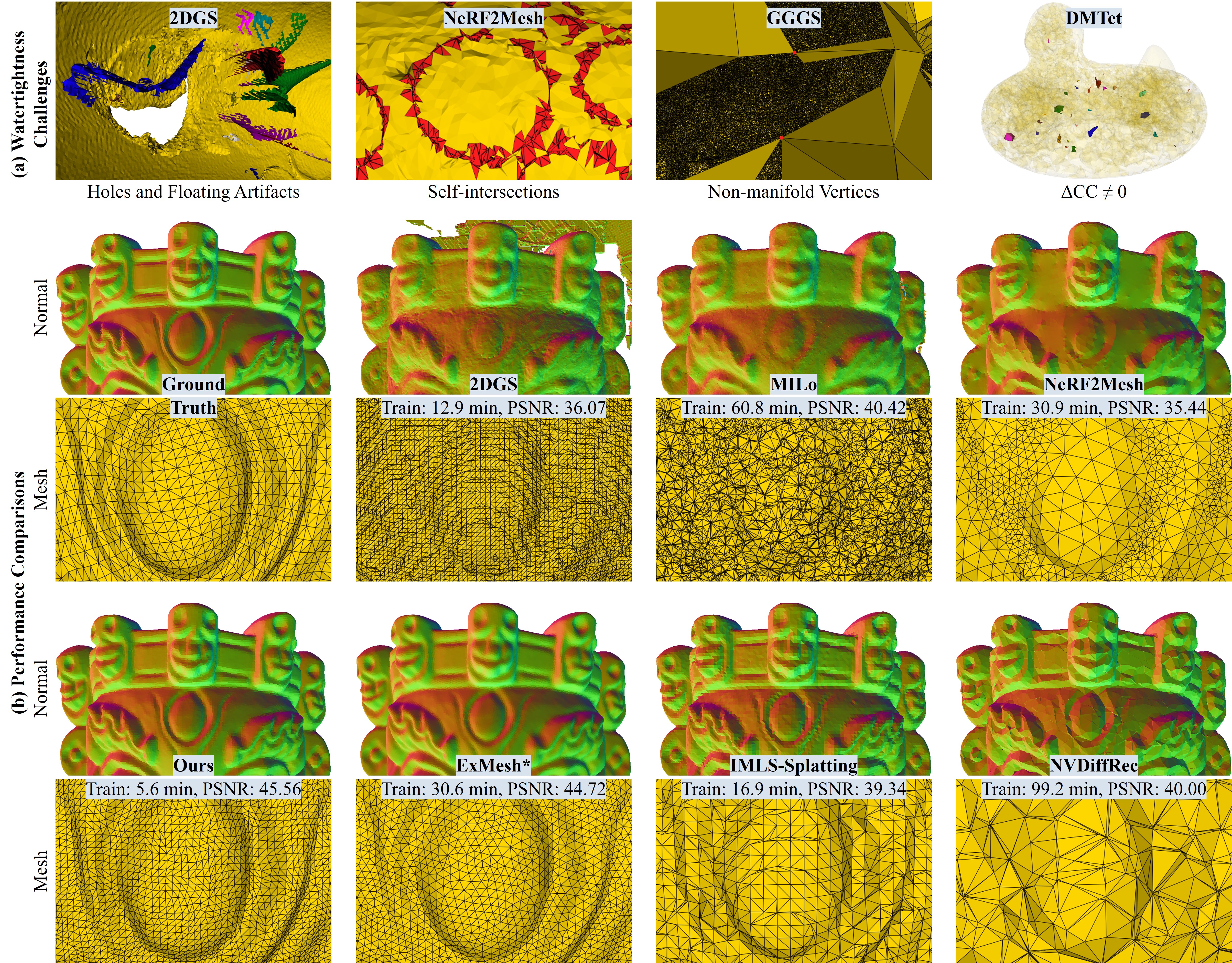}
\caption{Existing mesh reconstruction methods that rely on purely data-driven optimization cannot simultaneously achieve watertightness, geometric fidelity, triangle uniformity, and efficient training. We introduce a hybrid scene representation and a rule-based conversion module to address this challenge.} 
\end{figure*}

\section{Introduction}
Watertightness is not merely a quality preference but a functional requirement in downstream applications such as 3D printing, physical simulation, and industrial design. For example, boundary edges (BE) can cause 3D printing failures, non-manifold edges (NE) and non-manifold vertices (NV) can prevent finite-element mesh generation, and self-intersections (SI) can break collision detection. In this work, we present VoxWeave, which reconstructs watertight meshes from multi-view images with high geometric fidelity while keeping training costs low. 

Existing multi-view mesh reconstruction methods are designed primarily for forward-facing or object-centric captures, or for unbounded scenes; few of them specifically target watertight object reconstruction under a rigorous, explicit definition of watertightness. NeuManifold \cite{NeuManifold} adopts a restricted definition of watertightness that requires $BE = 0$. This criterion addresses only surface holes and open-boundary floating artifacts. Stutz et al. \shortcite{Stutz:2017} and Botsch et al. \shortcite{Botsch:2010} give a more comprehensive definition: a watertight mesh is a boundary-free 2-manifold surface that is also free of self-intersections. Specifically, such a mesh satisfies $BE = NE = NV = SI = 0$. Based on this criterion, we adopt an additional metric, Connected-Component Discrepancy ($\Delta\mathrm{CC}$), which is defined as the absolute difference between the number of connected components of the ground-truth mesh and that of the reconstructed mesh \cite{TetSphereSplatting}. $\Delta\mathrm{CC}$ captures topological errors---such as spurious splitting of a single object or closed floating artifacts---that would otherwise pass the 2-manifold checks. 

Under this strict watertightness criterion (i.e., $BE = NE = NV = SI = \Delta CC = 0$), we evaluate representative mesh reconstruction methods from the past five years on our newly built watertight-object dataset, using identical hardware. The baselines cover post-hoc mesh extraction, differentiable iso-surface extraction, and two-stage coarse-to-fine mesh reconstruction methods. Our evaluation reveals that most baselines fail to consistently produce watertight meshes and exhibit defects including holes, floating artifacts, self-intersections, non-manifold vertices, and incorrect connected components (Figure 2(a)). Moreover, although these baselines achieve competitive performance on rendering metrics such as PSNR and SSIM, they produce meshes containing blurred details and degenerate triangles, and train slowly (Figure 2(b)). 

We argue that watertightness is inherently a discrete topological property that gradient-based data-driven optimization alone cannot guarantee, whereas explicit rules are better suited to ensuring topological correctness. Most existing approaches utilize gradient descent to minimize a composite objective combining differentiable rendering losses with well-established geometric regularizers. Although such optimization penalizes topological defects, it operates via gradient updates in a continuous parameter space and therefore cannot guarantee their elimination. Optimizers can drive the loss down while the underlying topology remains corrupted, and the output mesh may still contain disconnected faces, floating artifacts, or spurious components. We call this rendering-geometry mismatch \textit{rendering cheating}: the multi-view renderings look plausible while the mesh is defective (Figures 2 and 11). In contrast, explicit rules directly manipulate the connectivity of geometric primitives regardless of the loss values, and can establish a valid topology prior to data-driven optimization. 

Although explicit rules are appealing, existing 3D representations are inherently limited for this task. Implicit representations such as Neural Radiance Fields (NeRFs) and Signed Distance Functions (SDFs) do not provide explicit geometric primitives for direct topology control. Gaussian-based representations lack built-in inter-primitive connectivity, making structured topological operations difficult. A triangle-mesh representation parameterizes geometry per triangle and can incur high computational costs when fine detail is required. We therefore propose a hybrid scene representation combining occupied voxels with B{\'e}zier patches. Occupied voxels lie on a regular 3D grid, which supports efficient neighbor queries; our patch-stitching rules are formulated directly in terms of this voxel adjacency. B{\'e}zier patches are well suited to seamless assembly because adjacent patches can share control points to enforce $C^{0}$ continuity along their shared boundary curve. Moreover, B{\'e}zier control-point positions can be optimized via differentiable rendering \cite{Worchel:2023}, and each patch covers a relatively large surface region, which yields a compact parameterization and enables efficient training. 

Overall, VoxWeave adopts a two-stage coarse-to-fine reconstruction pipeline. In the first stage, we train a lightweight NeRF model on multi-view images and extract occupied voxels that serve as a coarse topological scaffold. We then apply the proposed rule-based representation conversion module, which explicitly converts occupied voxels into a globally watertight B{\'e}zier surface. In the second stage, we jointly optimize the B{\'e}zier control points and the texture image using differentiable rendering. To preserve watertightness and mitigate triangle degeneracy during stage-2 optimization, we design normal- and area-based geometric regularizers tailored for our hybrid representation. Experiments on our dataset and the Myles dataset validate the effectiveness of our method. 

In summary, we make the following contributions:
\begin{itemize}
\item A hybrid 3D representation that combines topology-aware occupied voxels with differentiable B{\'e}zier patches and supports high-quality, efficient mesh reconstruction.
\item A rule-based conversion module that enforces watertightness by construction, avoiding topological defects caused by purely data-driven optimization. 
\item A set of dedicated geometric regularizers that suppress self-intersections and improve triangle uniformity in the output. 
\end{itemize}

\begin{table*}[t]
  \caption{Taxonomy of multi-view mesh reconstruction methods. We evaluate these methods on identical hardware---a desktop computer equipped with a single NVIDIA RTX 3080 GPU (10 GB VRAM). We assess training efficiency under two criteria: (i) no CUDA out-of-memory (OOM) error occurs during training, and (ii) the training time $T$ is less than ten minutes. The $\dagger$ indicates that NeRS is watertight only under specific topological assumptions; ``n/e'' stands for ``not evaluated''; an orange square indicates that OOM may occur for some test objects in our dataset under the method's default configuration.} 
  \label{table1}
  \begin{tabular}{l|l|c|cc}
    \hline
    Method & Scene Representation & Watertight & No OOM &$T<10$ min\\
    \hline
    NeRS \cite{NeRS} & Mesh Template & \textcolor{green}{\ding{51}}$^{\dagger}$ & n/e & n/e \\
    \hline
    
    PGSR \cite{PGSR} & Planar Gaussians & \textcolor{red}{\ding{56}} & \textcolor{orange}{$\blacksquare$} & \textcolor{red}{\ding{56}} \\
    2DGS \cite{2DGS} & Planar Gaussians & \textcolor{red}{\ding{56}} & \textcolor{green}{\ding{51}} & \textcolor{red}{\ding{56}} \\
    GGGS \cite{GGGS} & 3D Gaussians & \textcolor{red}{\ding{56}} & \textcolor{orange}{$\blacksquare$} & \textcolor{red}{\ding{56}} \\
    \hline
    
    DMTet \cite{DMTet} & SDF on a tetrahedral grid & \textcolor{red}{\ding{56}} & \textcolor{green}{\ding{51}} & \textcolor{red}{\ding{56}} \\
    FlexiCubes \cite{FlexiCubes} & SDF on a voxel grid & \textcolor{red}{\ding{56}} & \textcolor{green}{\ding{51}} & \textcolor{red}{\ding{56}} \\
    \hline
    
    NVDiffRec \cite{NVDiffRec} & Stage 1: DMTet \quad Stage 2: Mesh & \textcolor{red}{\ding{56}} & \textcolor{green}{\ding{51}} & \textcolor{red}{\ding{56}} \\  
    NeRF2Mesh \cite{NeRF2Mesh} & Stage 1: Instant-NGP \cite{InstantNGP} \quad Stage 2: Mesh & \textcolor{red}{\ding{56}} & \textcolor{green}{\ding{51}} & \textcolor{red}{\ding{56}} \\  
    IMLS-Splatting \cite{IMLS-Splatting} & Stage 1: 3D Gaussians \quad Stage 2: Mesh & \textcolor{red}{\ding{56}} & \textcolor{green}{\ding{51}} & \textcolor{red}{\ding{56}} \\  
    MILo \cite{MILo} & Stage 1: 3D Gaussians \quad Stage 2: Gaussians + SDF + Mesh & \textcolor{red}{\ding{56}} & \textcolor{green}{\ding{51}} & \textcolor{red}{\ding{56}} \\  
    ExMesh \cite{ExMesh} & Stage 1: PGSR \quad Stage 2: Mesh & \textcolor{red}{\ding{56}} & \textcolor{green}{\ding{51}} & \textcolor{red}{\ding{56}} \\  
    TopoSurfel \cite{TopoSurfel} & Stage 1: PGSR \quad Stage 2: Gaussian Surfels + Proxy Mesh & \textcolor{red}{\ding{56}} & \textcolor{orange}{$\blacksquare$} & \textcolor{red}{\ding{56}} \\  
    VoxWeave (ours) & Stage 1: Occupied Voxels \quad Stage 2: B{\'e}zier Surface & \textcolor{green}{\ding{51}} & \textcolor{green}{\ding{51}} & \textcolor{green}{\ding{51}} \\ 
    \hline
\end{tabular}
\end{table*}

\section{Related Work}
Multi-view 3D reconstruction has attracted substantial attention across the computer graphics and computer vision communities. We restrict our scope to methods that reconstruct meshes from multi-view images. We categorize these works into four major families according to how the mesh representation is incorporated and optimized, and separately discuss a distinct line of work on parametric surface representations. Table 1 summarizes this taxonomy. 

\subsection{Deforming a Template Mesh}
Differentiable rendering (e.g., \cite{DIB-R, SoftRas, PyTorch3D, NVdiffrast}) enables end-to-end mesh optimization supervised with multi-view images. Methods in this category (e.g., \cite{NeRS, DS, NDS}) are initialized from a simple template mesh (e.g., a unit sphere) and then fit the target geometry through per-vertex deformations. Direct vertex optimization is prone to undesired self-intersections and local minima, so these methods require careful initialization and geometric regularizers. Although these methods yield high-fidelity reconstructions under complex illumination and for arbitrary materials, they are inherently incapable of producing watertight meshes with arbitrary topology, as their outputs inherit the topology of the input template and thus cannot represent objects whose genus differs from that of the template. 

\subsection{Post-hoc Mesh Extraction}
Methods in this category first learn a scene representation and then extract meshes as a post-processing step. 

NeRF \cite{NeRF} and its variants (e.g., \cite{InstantNGP, DVGO, Plenoxels}) have popularized volumetric representations and coordinate-based multi-layer perceptrons (MLPs) for multi-view reconstruction. They produce high-quality renderings, yet their learned density fields do not encode surfaces explicitly. Meshes extracted from these fields via iso-surface extraction algorithms (e.g., Marching Cubes \cite{MarchingCubes}) frequently contain holes and floating artifacts. These defects stem from imprecise field estimates rather than from the extraction algorithms themselves. 

In contrast, the zero level set of an analytic SDF exactly defines a surface. With favorable gradient properties that support normal supervision and eikonal regularization \cite{IGR}, the SDF has become a popular choice for high-quality surface reconstruction. Nevertheless, training an SDF---whether parameterized by a large MLP (e.g., \cite{IDR, VolSDF, NeuS}) or stored at grid vertices with trilinear interpolation and a small MLP (e.g., \cite{Neuralangelo, Vox-Surf, NeuS2})---requires substantial computational resources. Critically, even a well-trained SDF only approximates the true surface; numerical errors and discretization artifacts can compromise the watertightness of the extracted mesh. 

3D Gaussian Splatting (3DGS) \cite{3DGS} achieves photorealistic novel view synthesis, yet its unstructured volumetric Gaussian primitives make accurate, direct surface extraction difficult. 2DGS \cite{2DGS} and PGSR \cite{PGSR} use TSDF fusion \cite{Curless:1996, KinectFusion} for surface recovery, but their mesh quality is limited by the multi-view consistency of the estimated depth maps. RaDe-GS \cite{RaDe-GS} and GGGS \cite{GGGS} improve depth estimation accuracy at the cost of increased computational overhead. 

For these post-hoc mesh extraction methods, watertightness is an incidental outcome rather than a hard constraint enforced during optimization. These methods cannot provide reliable watertightness guarantees for arbitrary inputs.

\subsection{Differentiable Iso-Surface Extraction}
Post-hoc mesh extraction cannot impose direct mesh constraints during training. To address this, researchers have developed differentiable iso-surface extraction methods that jointly learn a scene representation and produce a mesh. Representative works include DMTet \cite{DMTet} and FlexiCubes \cite{FlexiCubes}, which parameterize learnable SDFs on deformable tetrahedral grids and regular voxel grids, respectively. These approaches support flexible topology and can be integrated with physically based rendering for joint optimization over shape, material, and illumination \cite{NVDiffRec, NVDiffRecMC}. Nevertheless, these methods are subject to a resolution trade-off inherent to grid-based SDF parameterizations. High-resolution grids capture fine geometric details at the cost of a large parameter count and long training time, while coarse grids cannot represent complex shapes. Even though these methods generate a mesh inside the optimization loop, the underlying SDF is still optimized by gradient-based, data-driven training, which does not guarantee watertightness. 


\subsection{Two-Stage Coarse-to-Fine Reconstruction}
A growing body of work splits reconstruction into a coarse initialization stage and a fine mesh optimization stage. In the first stage, NeRF- or Gaussian-based representations are typically used to capture the global scene layout; a conversion module then produces an explicit mesh for stage-2 refinement. 

NeRF2Mesh \cite{NeRF2Mesh} employs Marching Cubes for cross-stage representation conversion. High-frequency noise and topological artifacts generated in this step propagate into subsequent optimization, resulting in meshes with blurred geometry and persistent defects. MILo \cite{MILo} constructs meshes differentiably from 3D Gaussians at each iteration and designs mesh-based regularizers to improve geometry, especially for thin structures. IMLS-Splatting \cite{IMLS-Splatting} introduces a differentiable implicit moving least squares algorithm tailored for 3D Gaussians and produces smoother surfaces, yet its grid-based intermediate SDF conversion step incurs considerable memory overhead at high grid resolutions. TopoSurfel \cite{TopoSurfel} differentiably generates a proxy mesh from Gaussian surfels \cite{GaussianSurfels}; the proxy mesh serves as a global geometric prior that in turn guides surfel normal alignment and density control. ExMesh \cite{ExMesh} optimizes meshes explicitly while periodically updating topology via adaptive vertex splitting and merging. 

Although these methods achieve low Chamfer Distance (CD) and high F-score, they do not explicitly enforce watertightness and thus cannot reliably produce watertight meshes. We also adopt a two-stage pipeline, but our design differs fundamentally. We introduce a rule-based representation conversion module between the two stages, which explicitly establishes watertightness before stage-2 optimization begins.

\subsection{Parametric Surfaces for Mesh Reconstruction}
Parametric surfaces are prevalent in computer-aided design and animation, owing to their inherent smoothness, compact representation of curved geometry, and support for resampling at arbitrary resolution. Sharma et al. \shortcite{ParSeNet} and Fu et al. \shortcite{Fu:2025} integrate parametric surfaces with deep learning to decompose 3D point clouds into collections of parametric patches in an end-to-end manner. Worchel et al. \shortcite{Worchel:2023} propose an efficient method for differentiable rendering of parametric surfaces, which enables their use in inverse graphics problems. However, automatically generating parametric patches from multi-view images and stitching them into a globally watertight surface remains an open problem.

Instead of fitting the whole object with a single high-order B{\'e}zier surface---which cannot represent complex topology or recover fine geometric details---we initialize one bicubic B{\'e}zier patch per occupied voxel. This choice provides strong spatial locality for subsequent geometric optimization. We further exploit the regular adjacency of the voxel grid to enforce watertight patch stitching using a set of explicit rules. Our design bridges the gap between independently parameterized patches and globally watertight meshes.

\section{Preliminaries}

\subsection{Bicubic B{\'e}zier Patches}
A parametric surface is a mapping from the two-dimensional parameter domain $(u,v)\in[0,1]^2$ to $\mathbb{R}^3$. B{\'e}zier surfaces are a canonical class of parametric surfaces. They have favorable characteristics such as the convex-hull property and intuitive geometric control. 

We choose bicubic B{\'e}zier patches as the geometric primitive for our stage-2 optimization: they admit closed-form evaluation via a compact matrix product, which makes them straightforward to differentiate with respect to their control points. For a bicubic B{\'e}zier patch, the mapping from parameter coordinates $(u,v)$ to a 3D surface point $\mathbf{P}(u,v)$ is: 
\begin{equation}
  \mathbf{P}(u,v)=\begin{bmatrix} 1 & u & u^2 & u^3 \end{bmatrix} \mathbf{M} \mathbf{C} \mathbf{M}^\top \begin{bmatrix} 1 & v & v^2 & v^3 \end{bmatrix}^\top
\end{equation}
where $\mathbf{C}$ denotes a $4 \times 4$ matrix of control points. The 16 control points collectively define one bicubic B{\'e}zier patch. The four corner entries of $\mathbf{C}$ are referred to as corner control points (CCPs). $\mathbf{M}$ is the constant basis matrix of the bicubic B{\'e}zier formulation and is not optimized; it is given by:
\[\mathbf{M} =
\begin{bmatrix}
1 & 0 & 0 & 0 \\
-3 & 3 & 0 & 0 \\
3 & -6 & 3 & 0 \\
-1 & 3 & -3 & 1
\end{bmatrix}
\]

\subsection{Patch Stitching Principle}
A bicubic B{\'e}zier patch lies within the convex hull of its 16 control points and interpolates its four CCPs. We group the 12 boundary control points into four boundary control point groups (BCPGs), with every pair of adjacent BCPGs sharing a common CCP, as illustrated in Figure 3. Evaluating each BCPG as a cubic B{\'e}zier curve yields the corresponding boundary curve of the patch. When two patches share an identical BCPG, their boundaries coincide exactly in 3D space, leaving no gap. This property forms the theoretical basis of our explicit stitching rules. 

\begin{figure}[ht]
  \centering
  \includegraphics[scale=0.42]{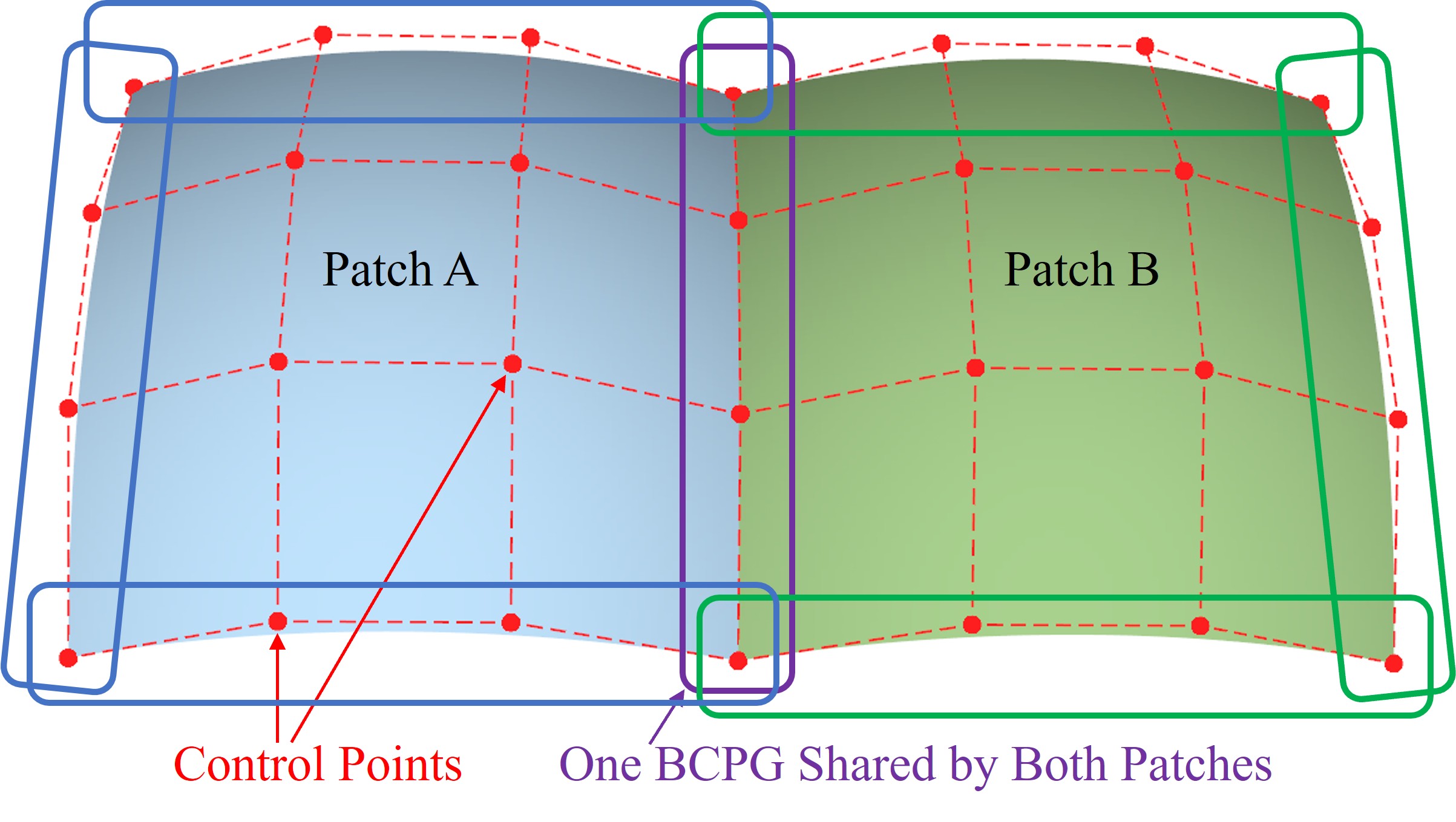} 
  \caption{Patch stitching. Two patches sharing an identical BCPG coincide exactly in 3D space.}
\end{figure}

\begin{figure}[ht]
  \centering
  \includegraphics[width=\columnwidth]{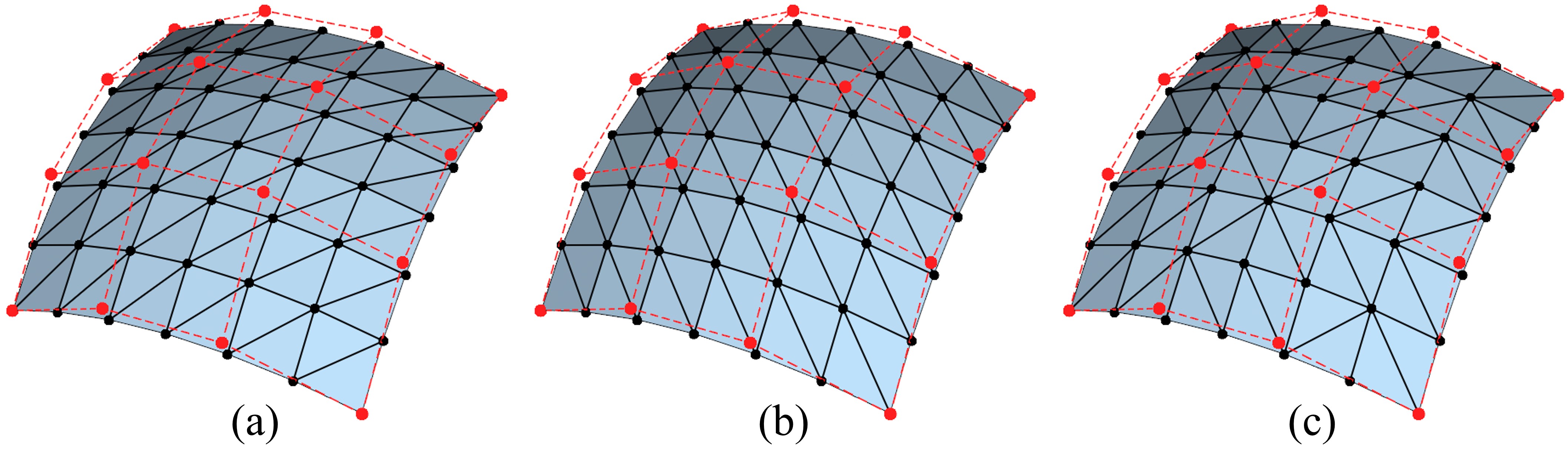}
  \caption{Three triangulation schemes (illustrated with $N_{s}=7$ for clarity). Each quad is split along one of its two diagonals, chosen either deterministically as in (a)/(b) or randomly as in (c).} 
\end{figure}

\subsection{Patch Triangulation Strategy}
We uniformly sample the parameter domain $(u,v)\in[0,1]^2$ with an $N_{s} \times N_{s}$ sampling grid for every patch, where $N_{s}$ is the parametric resolution along each dimension. This sampling scheme offers two key benefits. First, the fixed sampling grid allows us to reuse the triangle connectivity across optimization iterations and precompute the constant matrices in Eq. (1), both of which reduce per-iteration cost. Second, since two patches that share a BCPG share the same boundary curve, using the same $N_{s}$ for both patches ensures that their discretized boundary curves remain crack-free. 

For a given $N_{s}$, a continuous B{\'e}zier patch can be discretized into a quadrilateral mesh containing $(N_{s}-1)^{2}$ quads. To feed B{\'e}zier patches into our differentiable rendering pipeline, each quad is split into two triangles. We consider three triangulation variants. The first two are fixed-diagonal schemes, where each quad is split along a fixed diagonal (Figures 4(a) and 4(b)). The third scheme chooses a diagonal at random for each quad (Figure 4(c)). By default, we use scheme (a), which splits each quad along the top-right-to-bottom-left diagonal. Enabling random triangulation has a minor effect on reconstruction quality in most cases (Table 13).

\begin{figure*}[!t]
  \centering
  \includegraphics[width=\textwidth]{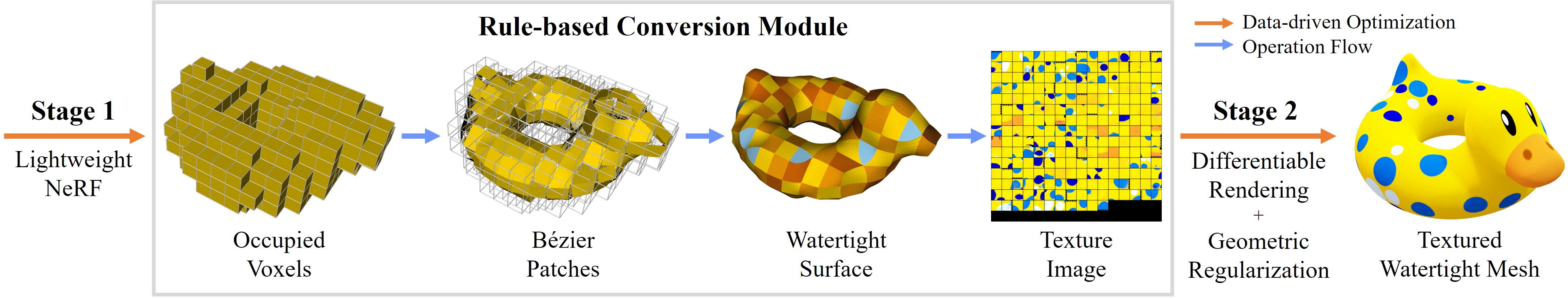}
  \caption{Overview. Our method separates topology construction from geometric refinement for more reliable watertightness guarantees. The first stage predicts occupied voxels from multi-view images via a lightweight NeRF to build a coarse topological scaffold. A rule-based conversion module then maps occupied voxels to a globally watertight B{\'e}zier surface. The second stage jointly optimizes B{\'e}zier control points and the texture image via differentiable rendering.} 
\end{figure*}

\begin{figure*}[!t]
  \centering
  \includegraphics[width=\textwidth]{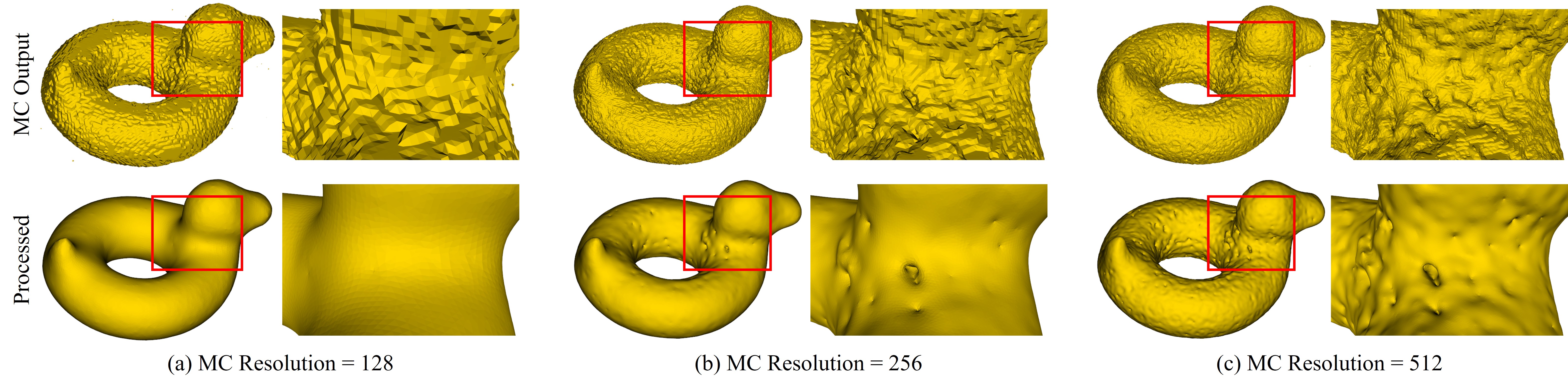}
  \caption{Our method keeps $\Omega_{1}$ coarse to avoid high-frequency noise. Top row: meshes extracted by Marching Cubes (MC) at increasing resolutions. Bottom row: the corresponding meshes after filtering and smoothing. Nevertheless, high-frequency noise persists in the processed meshes at high MC resolutions.} 
\end{figure*}

\section{Method}
\subsection{Overview}
VoxWeave is built on a hybrid scene representation that combines sparse occupied voxels with continuous parametric surfaces. The method produces high-quality watertight meshes through a two-stage, coarse-to-fine training pipeline whose two stages are joined by a rule-based representation conversion module (Figure 5). The first stage trains a lightweight NeRF to extract occupied voxels from multi-view images. The proposed conversion module then instantiates one bicubic B{\'e}zier patch per occupied voxel and establishes watertightness prior to stage-2 optimization using explicit patch-stitching rules based on voxel neighborhoods. In the second stage, we keep the topology fixed and jointly optimize the B{\'e}zier control points and the texture image via differentiable rendering. We further introduce a set of dedicated geometric regularizers that suppress self-intersections and improve overall triangle uniformity.

\subsection{Stage 1: Predicting Occupied Voxels}
We adapt the first training stage of NeRF2Mesh (built on Instant-NGP) to obtain a coarse density field for occupied voxel extraction and a coarse color field for texture image initialization. This stage requires only a few thousand iterations. We avoid direct voxelization of the density field, whose high-frequency fluctuations near surfaces hinder reliable patch culling. Instead, we apply Marching Cubes (MC) to obtain a coarse mesh $\Omega_{1}$, which is subsequently filtered, smoothed, and used to extract all occupied voxels. 

Because NeRF2Mesh relies on a high-resolution $\Omega_{1}$ to initialize its second stage, its output mesh inherits stair-step aliasing and topological artifacts from $\Omega_{1}$ (Figures 6 and 11). Our method decouples fine geometry from $\Omega_{1}$. We use a low-resolution MC to avoid high-frequency noise and rely on the B{\'e}zier patches to restore details during stage-2 optimization. A single patch contributes $2 \times (N_{s}-1)^{2}$ triangles, so the voxel grid only needs to resolve topology, not fine geometry; dense voxelization is thus unnecessary. 

\subsection{Rule-Based Conversion Module}
This section details how we convert occupied voxels into a globally watertight B{\'e}zier surface. Our rule-based conversion module consists of three geometric steps---patch initialization (Section 4.3.1), patch culling (Section 4.3.2), and patch stitching (Section 4.3.3)---followed by a dedicated texture mapping step (Section 4.3.4). 

\subsubsection{Patch Initialization}
Our stage-2 optimization leverages the local geometric expressiveness of B{\'e}zier patches to approximate the underlying surface. We instantiate exactly one bicubic B{\'e}zier patch per occupied voxel; Appendix A.2 details the full procedure. This initialization offers three advantages. 
\begin{itemize}
\item Each patch inherits the voxel-grid neighborhood of its host voxel, enabling direct retrieval of neighboring patches via 3D voxel indexing and simplifying the stitching logic. 
\item The 16 control points of each patch are generated by bilinear interpolation from its four CCPs and therefore lie exactly in the fitted plane, so every patch is inherently free of non-manifold elements and self-intersections. 
\item This initialization suppresses geometric variations within each voxel, isolating the downstream pipeline from high-frequency artifacts inherited from $\Omega_{1}$. 
\end{itemize}

\begin{figure}[ht]
  \centering
  \includegraphics[scale=0.42]{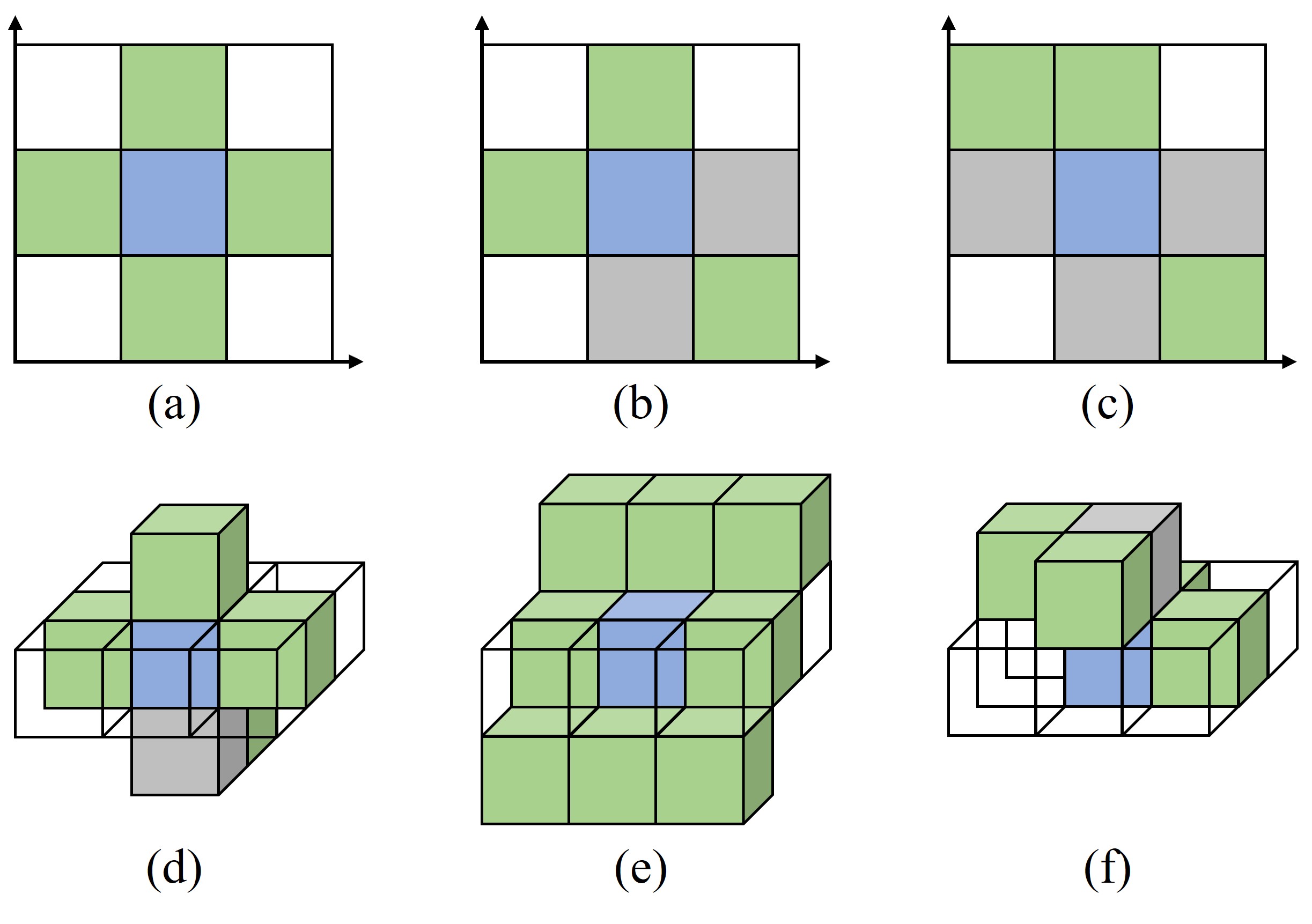}  %
  \caption{Patches whose neighborhood matches any of these six templates are retained (blue: host voxel of the current patch; green/gray: neighboring occupied/empty voxels; white: voxels of either type).}
\end{figure}

\subsubsection{Patch Culling}
The initial B{\'e}zier patch set contains interior, poorly connected, and redundant patches, whose presence would waste computation, interfere with stitching, and undermine watertightness. We therefore introduce a culling strategy to remove these patches; see Appendix A.3 for details. 

To avoid deleting topologically essential patches, we define six preservation templates based on the neighborhood pattern of each patch's host voxel (Figure 7). Patches matching any template are exempt from the culling process and are retained. 

\subsubsection{Patch Stitching} 
We stitch all B{\'e}zier patches into a seamless surface using basic stitching rules, supplementary stitching rules, and hole-closing patch-insertion mechanisms. We denote the set of B{\'e}zier patches by $\Gamma$. Each patch is indexed by a subscript, e.g., $\Gamma_p$. The set of triangles of patch $\Gamma_p$ is denoted by $T_p$.

\begin{figure}[t]
  \centering
  \includegraphics[scale=0.5]{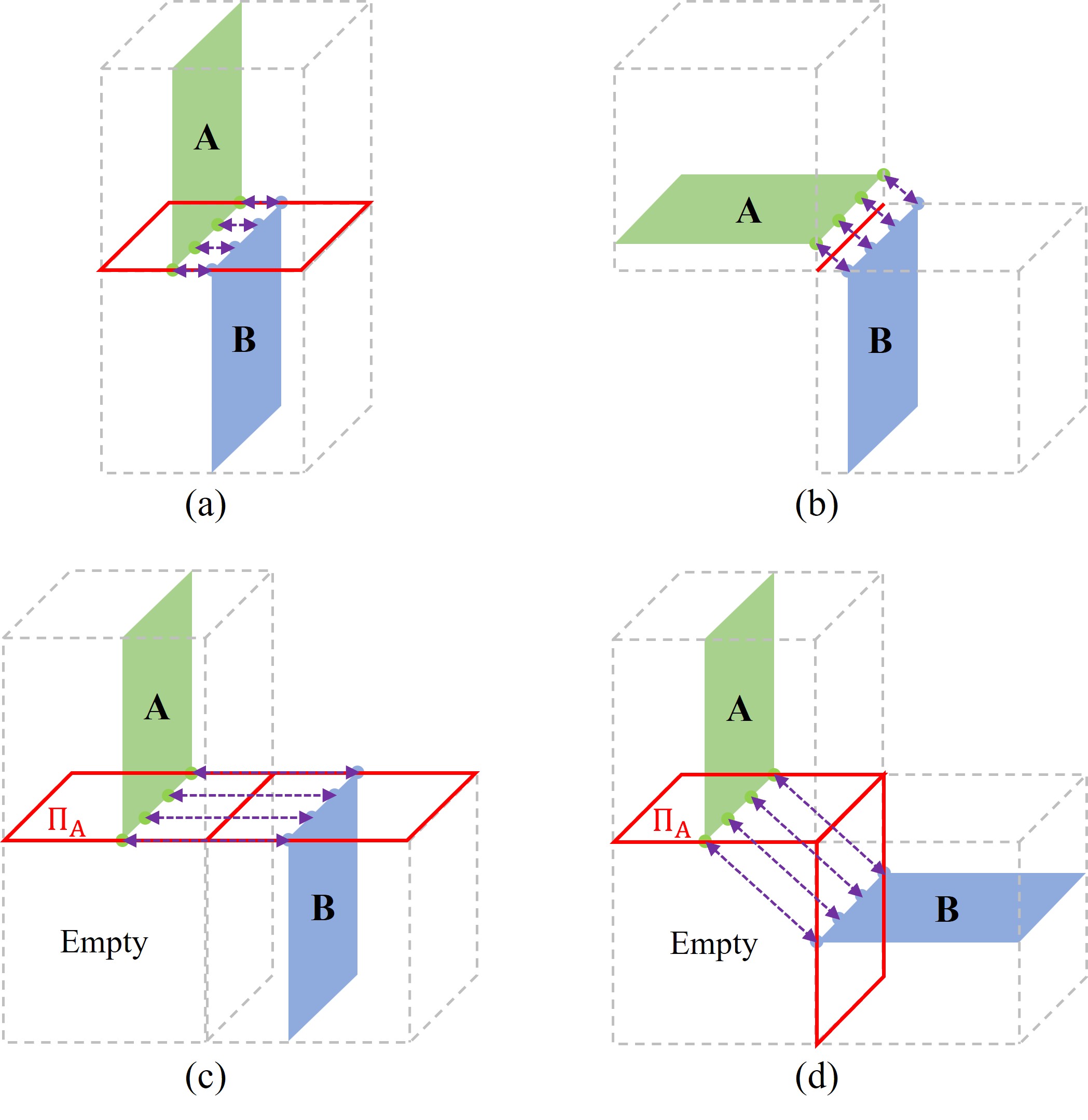}  
  \caption{Three basic stitching rules. (a) Rule 1 for the face-adjacent case. (b) Rule 2 for the edge-adjacent case. (c, d) Two distinct configurations of Rule 3. Green and blue denote neighboring patches A and B. Red highlights the host-voxel faces or edges associated with the two BCPGs selected for stitching, and purple arrows denote valid BCPG pairs.}
\end{figure}

\textit{Basic Stitching Rules}. Our patch-initialization scheme enables the patch-stitching rules to be formulated based on host-voxel adjacency. Only occupied neighbors participate in stitching, so neighbor queries are local and inexpensive. We classify neighbors into three types: face-adjacent, edge-adjacent, and vertex-adjacent. We stitch only face- and edge-adjacent patches, as vertex-adjacent voxels touch only at a corner point and cannot support a valid stitching interface. 
\begin{itemize}
\item Rule 1 is the primary rule. Consider two patches $\Gamma_{A}$ and $\Gamma_{B}$ whose host voxels are face-adjacent, and let $\mathrm{BCPG}_{A,i}$ and $\mathrm{BCPG}_{B,j}$ ($i,j \in \{1,2,3,4\}$) denote any unpaired BCPGs of $\Gamma_{A}$ and $\Gamma_{B}$, respectively. $\mathrm{BCPG}_{A,i}$ and $\mathrm{BCPG}_{B,j}$ are paired if their associated boundary curves lie near the shared voxel face (Figure 8(a)). See Appendix A.4 for thresholds. 
\item Rule 2 applies to two patches $\Gamma_{A}$ and $\Gamma_{B}$ whose host voxels are edge-adjacent; their unpaired $\mathrm{BCPG}_{A,i}$ and $\mathrm{BCPG}_{B,j}$ are paired if their associated boundary curves lie near the shared voxel edge (Figure 8(b)). 
\item Rule 3 handles configurations not covered by Rules 1 and 2, as illustrated in Figures 8(c) and 8(d). For patch $\Gamma_{A}$, the boundary curve corresponding to $\mathrm{BCPG}_{A,i}$ lies near only one voxel face $\Pi_{A}$; therefore, Rule 2 does not apply, because it requires two voxel faces to determine a voxel edge. Rule 1 does not apply either, because the voxel across $\Pi_{A}$ is empty. We therefore examine the four voxels that are edge-adjacent to the host voxel across the edges of $\Pi_{A}$ to seek a compatible $\mathrm{BCPG}_{B,j}$. Multiple candidate matches may exist, creating pairing conflicts. We resolve these conflicts by scoring candidates using boundary-orientation consistency and spatial proximity. 
\end{itemize}

We apply the rules over several rounds. In each round, we apply exactly one rule at a rule-specific threshold (Appendix A.4); the rounds are ordered so that the most reliable matches are identified first. For each matched BCPG pair, the corresponding control points are merged into shared entries in the control-point pool. 

\textit{Supplementary Stitching Rules}. Basic stitching rules cover most configurations but do not handle two rare edge cases. Since adjacent BCPGs of a patch share a CCP (Section 3.2), the first and last control points of every BCPG are CCPs. We exploit this property to design two supplementary rules for the remaining cases. 
\begin{itemize}
\item Case 1: As shown in Figure 9(a), the blue patch has an unpaired $\mathrm{BCPG}_{i}$. If the two CCPs of $\mathrm{BCPG}_{i}$ have already been paired through their other incident BCPGs and are mapped to the same entry in the control-point pool, then the four control points of $\mathrm{BCPG}_{i}$ are merged into a single control point, collapsing that boundary curve to a point. 
\item Case 2: As shown in Figure 9(b), the orange patches $\Gamma_{A}$ and $\Gamma_{B}$ each have an unpaired BCPG. $\mathrm{BCPG}_{A,i}$ and $\mathrm{BCPG}_{B,j}$ are paired by transitivity when the two CCPs of $\mathrm{BCPG}_{A,i}$ and the two CCPs of $\mathrm{BCPG}_{B,j}$ have already been paired through their other incident BCPGs. 
\end{itemize}

\begin{figure}[ht]
  \centering
  \includegraphics[scale=0.48]{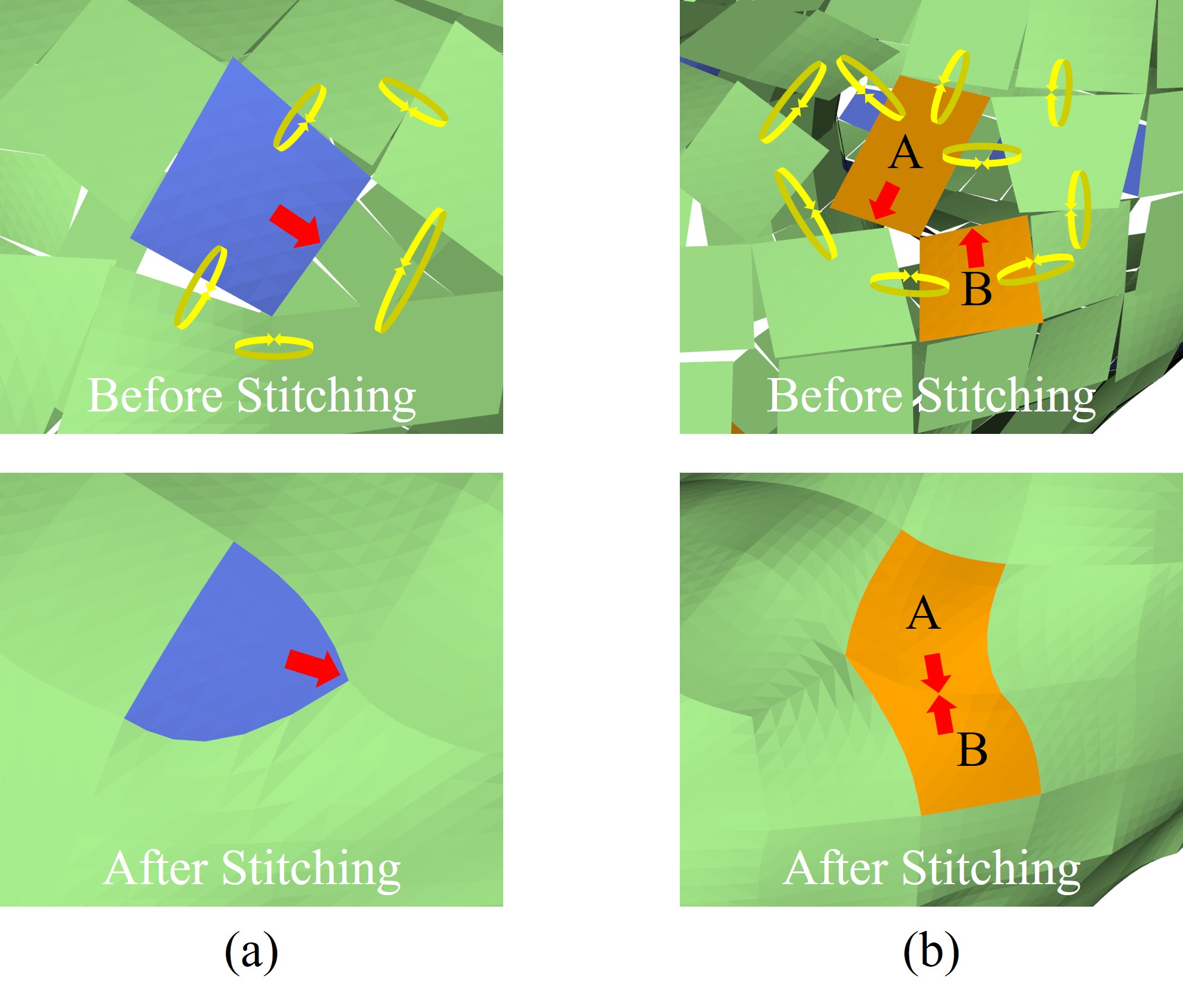}  
  \caption{Two supplementary stitching rules. (a) The blue patch has a BCPG that collapses to a single control point. (b) The two orange patches each have an unpaired BCPG that can be paired by transitivity. Green denotes fully stitched patches; red arrows point to unpaired BCPGs; gold arrows denote paired BCPGs.}
\end{figure}

\begin{figure}[ht]
  \centering
  \includegraphics[width=\columnwidth]{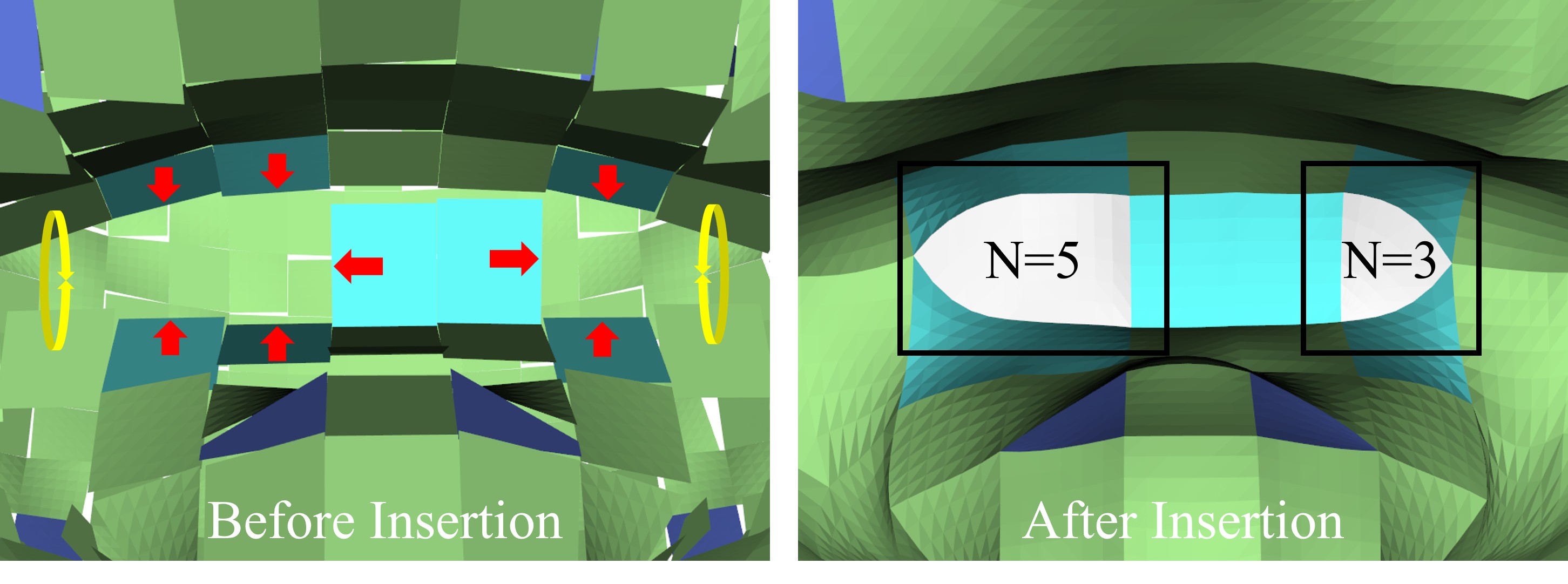}
  \caption{Hole-closing patch-insertion mechanisms. We show a 3-BCPG loop sealed by one patch and a 5-BCPG loop repaired with two patches. White indicates inserted patches.}
\end{figure}

\textit{Hole-Closing Patch-Insertion Mechanisms}. Small holes, although infrequent, may persist after stitching; they manifest as closed loops bounded by unpaired BCPGs (Figure 10). The number of inserted patches is determined by $L$, the number of BCPGs bounding the loop. We insert one patch for $L\in\{3,4\}$, and two for $L\in\{5,6\}$. Loops with $L>6$ correspond to large holes, which are treated as conversion failures; we attribute them to an inappropriate MC resolution or voxel size. For odd $L$, one BCPG of one of the inserted patches is collapsed, as introduced earlier. 

\subsubsection{Texture Mapping} 
We represent surface appearance with an unlit texture-mapped model, where surface radiance is sampled directly from a pre-defined texture image. We divide the UV plane into $\lceil\sqrt{|\Gamma|}\rceil \times \lceil\sqrt{|\Gamma|}\rceil$ square tiles separated by padding. This UV layout assigns one tile to each patch, leaving some tiles unused when $|\Gamma|$ is not a perfect square. Once the B{\'e}zier patch set $\Gamma$ is fixed, the UV parameterization is fully determined and is kept fixed during stage-2 optimization. 

We initialize the texture image from the stage-1 model, whose color field supplies a coarse color prior. Visible texture seams initially appear along patch boundaries. During stage-2 optimization (Section 4.4), differentiable rendering backpropagates gradients to the texture image, eliminating these seams and producing a visually seamless appearance across patch boundaries.

In summary, our rule-based conversion module outputs: (i) a global control-point pool that stores all unique control-point coordinates; (ii) an index map that records the pool indices of the 16 control points for each bicubic B{\'e}zier patch; and (iii) a texture image that models the appearance of the resulting B{\'e}zier surface.

\begin{table}[ht]
  \caption{Notation for the geometric quantities used in our loss function.}
  \label{table2}
  \centering
  \begin{tabular}{l l}
    \hline
    Symbol & Definition\\
    \hline
    $\Gamma$ & The set of all B{\'e}zier patches \\
    $|\Gamma|$ & The number of patches \\
    $T_p$ & The set of triangles of patch $\Gamma_p$ \\
    $\Lambda$ & The set of triangle pairs $(t_{1}, t_{2})$ that share an edge \\
    $|\Lambda|$ & The number of triangle pairs that share an edge \\
    $\mathbf{n}_{t}$ & Unnormalized cross-product normal of triangle $t$ \\
    $\hat{\mathbf{n}}_{t}$ & Unit normal of triangle $t$, $\hat{\mathbf{n}}_{t}=\mathbf{n}_{t}/ \lVert \mathbf{n}_{t} \rVert$ \\
    $a_{t}$ & Area of triangle $t$, $a_{t}=\lVert \mathbf{n}_{t} \rVert/2$  \\
    $\mathbf{N}_{p}$ & Normal of patch $p$, $\mathbf{N}_{p}=\mathrm{mean}(\hat{\mathbf{n}}_{t}), t \in T_{p} $ \\
    $A_{p}$ & Area of patch $p$, $A_{p}=\mathrm{sum}(a_{t}), t \in T_{p}$ \\
    \hline
\end{tabular}
\end{table}

\begin{table*}[t]
  \caption{Quantitative comparison of topological metrics on our dataset. For each method, metrics are averaged over the objects for which training completed without OOM; the watertight rate is the fraction of those objects satisfying the strict watertightness condition $BE = NE = NV = SI = \Delta CC = 0$. An asterisk denotes a modified variant (see Appendix B.1 for details). See Appendix Table 14 for per-object results.}  
  \label{table3}
  \centering
  \begin{tabular}{l|ccccc|c}
    \hline
    Method & BE (\%)$\downarrow$ & NE (\%)$\downarrow$ & NV (\%)$\downarrow$ & SI (\%)$\downarrow$ & $\Delta\mathrm{CC}$$\downarrow$ & Watertight rate (\%)$\uparrow$ \\
    \hline
    2DGS (30k)&0.5484&0&0.0059&0&21.29&14.29 \\
    PGSR (30k)&1.5629&0&0.0187&0&0&0 \\
    GGGS (30k)&0.0017&0&0.0001&0&0&\cellcolor{my3}57.14 \\
    \hline
    DMTet (15k)&0&0&0&0&54.00&14.29 \\
    \hline
    NVDiffRec (15k+15k)&0&0&0&9.5079&54.00&0 \\
    NeRF2Mesh (30k+30k)&3.6461&0&0&13.1007&73.86&0 \\
    NeRF2Mesh* (30k+30k)&0.0963&0&0&6.0656&11.00&0 \\
    IMLS-Splatting (30k+20k)&0&0&0&0&16.00&28.57 \\
    MILo (8k+10k)&0.0044&0&0.0002&0&42.00&0 \\
    ExMesh* (3k+10k)&0.0027&0&0&0&0.71&\cellcolor{my2}85.71 \\
    TopoSurfel (15k+10k)&4.8010&0&0.0324&0&0&0 \\
    VoxWeave (ours, 3k+12k)&0&0&0&0&0&\cellcolor{my1}100 \\
    \hline
\end{tabular}
\end{table*}

\begin{table*}[t]
  \caption{Quantitative comparison of geometric accuracy (CD, F-score), rendering quality (PSNR, SSIM, LPIPS), and training time (measured in minutes) on our dataset. Notation follows that of Table 3. A dash indicates that the metric is not applicable to NVS methods. See Appendix Table 14 for per-object results.} 
  \label{table4}
  \centering
  \begin{tabular}{l|cc|ccc|c}
    \hline
    Method & CD ($\times 10^{-3}$)$\downarrow$ & F-score$\uparrow$ & PSNR$\uparrow$ & SSIM$\uparrow$ & LPIPS$\downarrow$ & Training Time (min)$\downarrow$ \\
    \hline
    2DGS (30k)&430.9925&0.4185&37.7729&0.9803&0.0356&\cellcolor{my2}12.26 \\
    PGSR (30k)&10.9982&0.3323&26.9089&0.9594&0.0507&48.63 \\
    GGGS (30k)&1.4126&0.4214&\cellcolor{my3}37.9924&\cellcolor{my1}0.9911&\cellcolor{my2}0.0119&104.17 \\
    \hline
    DMTet (15k)&2.8123&0.3481&36.6223&\cellcolor{my3}0.9820&\cellcolor{my3}0.0214&61.70 \\
    \hline
    NVDiffRec (15k+15k)&2.8326&0.3522&36.5480&0.9802&0.0283&99.76 \\
    NeRF2Mesh (30k+30k)&2.8963&0.4718&37.1687&0.9793&0.0281&31.37 \\
    NeRF2Mesh* (30k+30k)&1.5894&0.4708&36.8650&0.9753&0.0321&28.26 \\
    IMLS-Splatting (30k+20k)&1.4662&0.4034&37.2074&0.9820&0.0266&16.25 \\
    MILo (8k+10k)&\cellcolor{my3}1.2958&\cellcolor{my1}0.5572&\cellcolor{my2}39.7804&\cellcolor{my2}0.9833&0.0349&58.10 \\
    ExMesh* (3k+10k)&\cellcolor{my2}0.9083&\cellcolor{my3}0.5316&36.1402&0.9704&0.0285&\cellcolor{my3}15.36 \\
    TopoSurfel (15k+10k)&20.0524&0.2782&23.1264&0.9380&0.0782&92.35 \\
    VoxWeave (ours, 3k+12k)&\cellcolor{my1}0.8269&\cellcolor{my2}0.5564&\cellcolor{my1}40.2993&\cellcolor{my1}0.9911&\cellcolor{my1}0.0098&\cellcolor{my1}4.42 \\
    \hline
    FastGS (30k, NVS)&-&-&36.2393&0.9770&0.0453&2.23 \\
    \hline
\end{tabular}
\end{table*}

\subsection{Stage 2: Fine-tuning the B{\'e}zier Surface}
This stage jointly optimizes B{\'e}zier control-point positions and the texture image using differentiable rendering, while keeping topology fixed. We minimize the following loss function: 
\begin{equation}
  \mathcal{L} = \lambda_{R} \mathcal{L}_{R} + \mathcal{L}_{G}
\end{equation}
where $\mathcal{L}_{R}$ is the L1 rendering loss between the rendered images and the corresponding input images. For the geometric regularization loss $\mathcal{L}_{G}$, existing approaches often combine Laplacian smoothing \cite{Laplacian:2006, Desbrun:1999} and normal consistency constraints, as formulated in Eq. (3). However, this combination tends to over-smooth fine details, especially for objects with sharp features. We design a tailored geometric regularization loss $\mathcal{L}_G^\mathrm{ours}$ (Eq. (4)), in which the term-wise weighting balances smoothness and detail preservation more flexibly than Eq. (3). Table 2 summarizes the notation used in this section.
\begin{equation}
  \mathcal{L}_G = \lambda_{L} \mathcal{L}_{Laplacian} + \lambda_{N} \mathcal{L}_{normal}  
\end{equation}
\begin{equation}
  \mathcal{L}_G^\mathrm{ours} = \lambda_{N1} \mathcal{L}_{normal1} + \lambda_{N2} \mathcal{L}_{normal2} + \lambda_{A1} \mathcal{L}_{area1} + \lambda_{A2} \mathcal{L}_{area2}
\end{equation}
\begin{equation}
  \mathcal{L}_{normal1} = \frac{1}{|\Lambda|} \sum_{(t_{1}, t_{2}) \in \Lambda}(1-\hat{\mathbf{n}}_{t_{1}} \cdot \hat{\mathbf{n}}_{t_{2}})  
\end{equation}
\begin{equation}
  \mathcal{L}_{normal2} = \frac{1}{|\Gamma|} \sum_{p=1}^{|\Gamma|}(1-\lVert \mathbf{N}_{p} \rVert) 
\end{equation}
\begin{equation}
  \mathcal{L}_{area1} = \frac{1}{|\Gamma|} \sum_{p=1}^{|\Gamma|} \mathrm{Var}_{t \in T_{p}}(a_{t})
\end{equation}
\begin{equation}
  \mathcal{L}_{area2} = \mathrm{Var}_{p=1,\ldots,|\Gamma|}(A_{p})  
\end{equation}

$\mathcal{L}_{normal1}$ (Eq. (5)) penalizes normal variation between adjacent triangles, and $\mathcal{L}_{normal2}$ (Eq. (6)) discourages folding and twisting within each patch. $\mathcal{L}_{area1}$ (Eq. (7)) reduces area variation within each patch, thereby indirectly suppressing the formation of sliver triangles. $\mathcal{L}_{area2}$ (Eq. (8)) restricts area imbalance across all patches to avoid excessive stretching or compression. All terms are computed from the cross product of two edge vectors of each triangle and are therefore inexpensive to evaluate. 

\begin{figure*}[t]
  \centering
  \includegraphics[width=\textwidth]{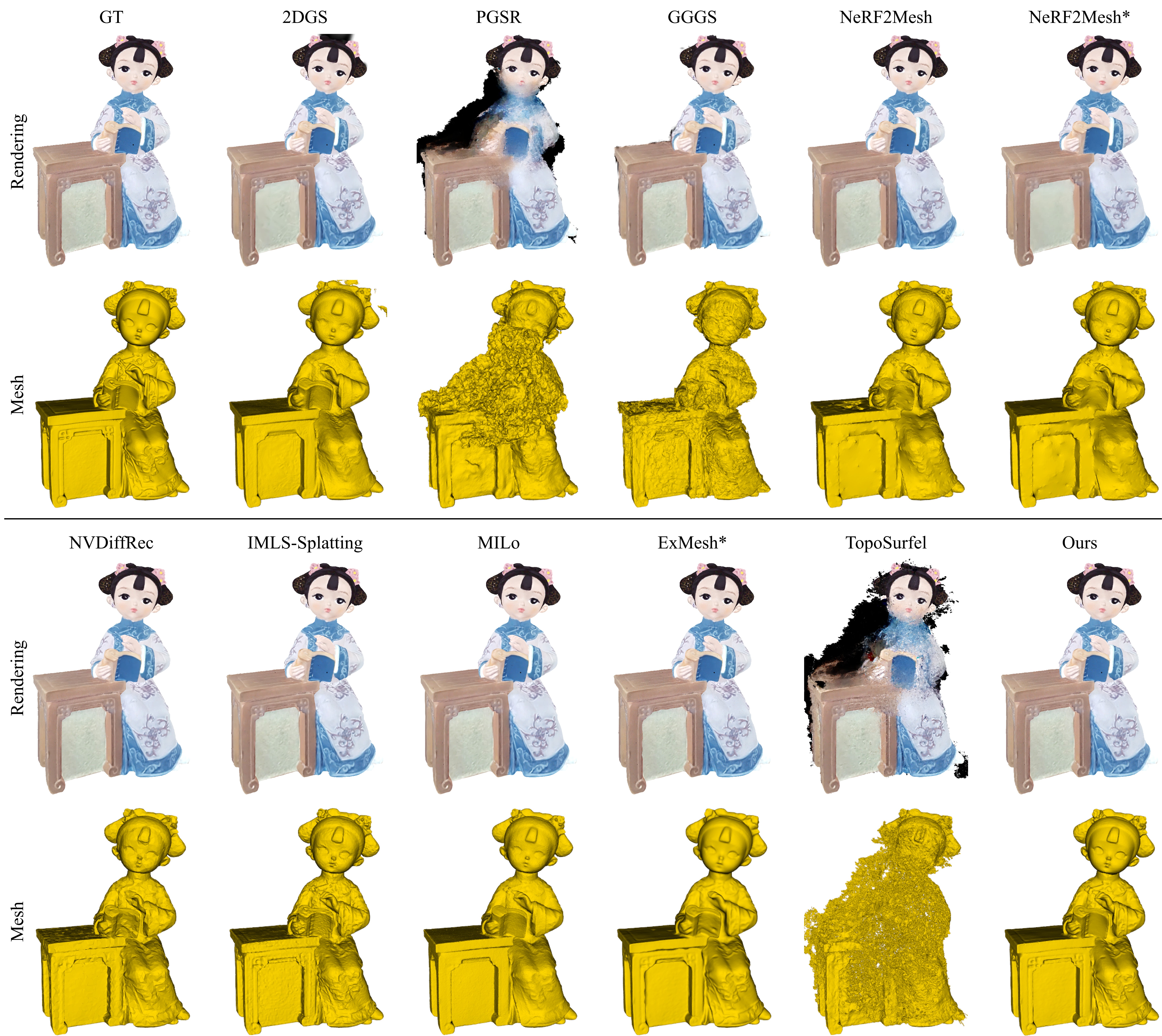}  
  \caption{Visualization of rendering and geometric quality for the object \texttt{girl} in our dataset. Our dataset uses a black background; we re-render the reconstructions on a white background for better visualization. Competing methods exhibit \textit{rendering cheating}, in which visually plausible renderings mask underlying flawed meshes. In contrast, our reconstructed B{\'e}zier surfaces maintain global smoothness while preserving fine-grained details.}
\end{figure*}

\section{Experiments}
We evaluate our method on two datasets and compare it with state-of-the-art approaches in terms of watertightness, geometric accuracy, rendering quality, and training efficiency. We then analyze the contribution of the proposed components. Appendix C shows two applications demonstrating the practical utility of our method.

\subsection{Datasets}
Most public multi-view datasets contain non-watertight objects and unobserved regions, making them unsuitable for quantitative evaluation of watertight mesh reconstruction. We therefore construct a synthetic RGB dataset that contains seven individual objects with diverse shapes, appearances, and topologies; see Appendix A.1 for details. All ground-truth meshes are normalized to fit within the $[-1,1]^3$ bounding box and rendered at a resolution of $1024 \times 1024$ using an unlit texture-based appearance model. Each object in the dataset has 100 training, 100 validation, and 100 test views, and the dataset follows the same format as the NeRF Synthetic dataset. 

Because FlexiCubes is trained solely with depth supervision, we likewise perform depth-supervised geometry reconstruction on the Myles dataset \cite{Myles:2014} to enable a direct comparison. We select three representative objects: \texttt{block}, \texttt{sculpt}, and \texttt{knot100K}, whose genera are 3, 2, and 1, respectively. These shapes combine smooth regions with sharp features.

\subsection{Implementation}
We run all experiments on a desktop computer equipped with a single NVIDIA RTX 3080 GPU (10 GB VRAM). Implementation details of the baselines and evaluation metrics are provided in Appendix B.1 and Appendix B.2, respectively. We do not evaluate NeuManifold because it is only partially open-sourced. NeRF2Mesh* and ExMesh* refer to two variants that we modified from their official implementations. 

The two stages of our method are trained for 3k and 12k iterations, respectively. We use a $2048 \times 2048$ texture image and set the parametric resolution $N_{s}$ to 4 for all B{\'e}zier patches. We optimize B{\'e}zier control-point positions and the texture image using the Adam optimizer, with a separate learning rate for each parameter group. Both learning rates decay exponentially to 10\% of their initial values. Additional hyperparameters for the two stages are reported in Appendix A.6. 

\begin{table*}[t]
  \caption{Quantitative comparison of self-intersections (SI), geometric accuracy (CD, F-score), and triangle uniformity (AR, RR, SA) on the Myles dataset. \#T and \#V denote the numbers of triangles and vertices, respectively. The values of BE, NE, NV, and $\Delta\mathrm{CC}$ are zero for both methods and are therefore omitted.} 
  \label{table5}
  \centering
  \begin{tabular}{l|l|cc|c|cc|ccc}
    \hline
    Object & Method & \#T & \#V & SI (\%)$\downarrow$ & CD ($\times 10^{-3}$)$\downarrow$ & F-score$\uparrow$ & AR $>4$ (\%)$\downarrow$ & RR $>4$ (\%)$\downarrow$ & SA $<10^\circ$ (\%)$\downarrow$ \\
    \hline
    \multirow{2}{*}{block} &FlexiCubes&22376&11186&0.2816&0.9695&0.1927&\cellcolor{my1}2.8468&\cellcolor{my1}3.3786&\cellcolor{my1}2.4446 \\
	&VoxWeave (ours)&22368&11180&\cellcolor{my1}0&\cellcolor{my1}0.8959&\cellcolor{my1}0.1978&5.9639&9.1291&4.3097 \\
    \hline
    \multirow{2}{*}{sculpt}&FlexiCubes&34192&17094&0.4007&0.6146&0.2246&2.7667&3.4686&2.3017 \\
	&VoxWeave (ours)&34014&17005&\cellcolor{my1}0&\cellcolor{my1}0.6011&\cellcolor{my1}0.2393&\cellcolor{my1}0.7997&\cellcolor{my1}1.6199&\cellcolor{my1}0.5615 \\
    \hline
    \multirow{2}{*}{knot100K}&FlexiCubes&98800&49400&0.0071&0.1089&0.8397&1.7520&2.5496&1.3968 \\
	&VoxWeave (ours)&98724&49362&\cellcolor{my1}0&\cellcolor{my1}0.1079&\cellcolor{my1}0.8520&\cellcolor{my1}0.7556&\cellcolor{my1}1.7909&\cellcolor{my1}0.3181 \\
    \hline
\end{tabular}
\end{table*}

\begin{table*}[t]
  \caption{Comparison of training resource consumption on the Myles dataset. \#Parameters denotes the number of learnable parameters. The memory usage includes both PyTorch allocations and cached memory; Windows shared GPU memory is used when VRAM is insufficient.}
  \label{table6}
  \centering
  \begin{tabular}{l|l|cc|c|ccc}
    \hline
    Object & Method & Batch Size & Iterations & Voxel Size & \#Parameters$\downarrow$ & Memory (GB)$\downarrow$ & Training Time (min)$\downarrow$ \\
    \hline
    \multirow{2}{*}{block}&FlexiCubes&8&1k&0.03125&6603524&9.60&51.95 \\
	&VoxWeave (ours)&1&15k (3k+12k)&0.0729&\cellcolor{my1}33540&\cellcolor{my1}3.01&\cellcolor{my1}2.95 (0.71+2.24) \\
    \hline
    \multirow{2}{*}{sculpt}&FlexiCubes&8&1k&0.03125&6603524&9.60&55.27 \\
	&VoxWeave (ours)&1&15k (3k+12k)&0.07&\cellcolor{my1}51015&\cellcolor{my1}3.01&\cellcolor{my1}3.12 (0.71+2.41) \\
    \hline
    \multirow{2}{*}{knot100K}&FlexiCubes&8&1k&0.02&25121204&11.46&67.42 \\
	&VoxWeave (ours)&1&15k (3k+12k)&0.03815&\cellcolor{my1}148086&\cellcolor{my1}3.02&\cellcolor{my1}6.06 (0.72+5.34) \\
    \hline
\end{tabular}
\end{table*}

\subsection{Results}
\subsubsection{Evaluation on Our Dataset}
We evaluate geometry and appearance reconstruction on our dataset.

\textit{Watertightness}. As summarized in Table 3, our method is the only method that satisfies the strict watertightness condition ($BE = NE = NV = SI = \Delta CC = 0$) for all seven test objects. Although DMTet and IMLS-Splatting produce meshes that satisfy the partial watertightness condition $BE = NE = NV = SI = 0$, they yield non-zero $\Delta\mathrm{CC}$, indicating incorrect topology. The outputs of methods such as 2DGS, PGSR, NeRF2Mesh, and TopoSurfel contain boundary edges, which manifest as incomplete surfaces or floating artifacts (Figures 2 and 11). Non-manifold vertices arise when two triangle sheets meet at a single vertex, and this anomaly appears mainly around floating artifacts (Figure 2(a)). NVDiffRec, NeRF2Mesh, and NeRF2Mesh* exhibit substantial self-intersections.

\textit{Mesh Accuracy}. As summarized in Table 4, our method yields the lowest average CD; its average F-score is higher than all baselines except MILo. See Figures 2 and 11 for visual comparisons. Unlike methods in which the stage-2 mesh inherits the vertex layout of the stage-1 coarse mesh, our method converts the coarse mesh into a parametric representation (namely, a B{\'e}zier surface) using explicit rules. This yields reconstructions that align accurately with the ground-truth surfaces and contain no holes or floating artifacts. 

\textit{Rendering Quality}. As reported in Table 4, our method achieves the highest average PSNR, an average SSIM comparable to the best baseline (GGGS), and the lowest average LPIPS. We attribute these performance gains mainly to the accurate alignment of our reconstructed meshes with the ground-truth surfaces, which in turn leads to more realistic rendered images.

\textit{Training Time}. As quantified in Table 4, our method trains much faster than all other mesh reconstruction baselines; the only method that is faster to train is FastGS \cite{FastGS}, which is designed for novel view synthesis (NVS) rather than mesh reconstruction. 

\begin{figure}[ht]
  \centering
  \includegraphics[width=\columnwidth]{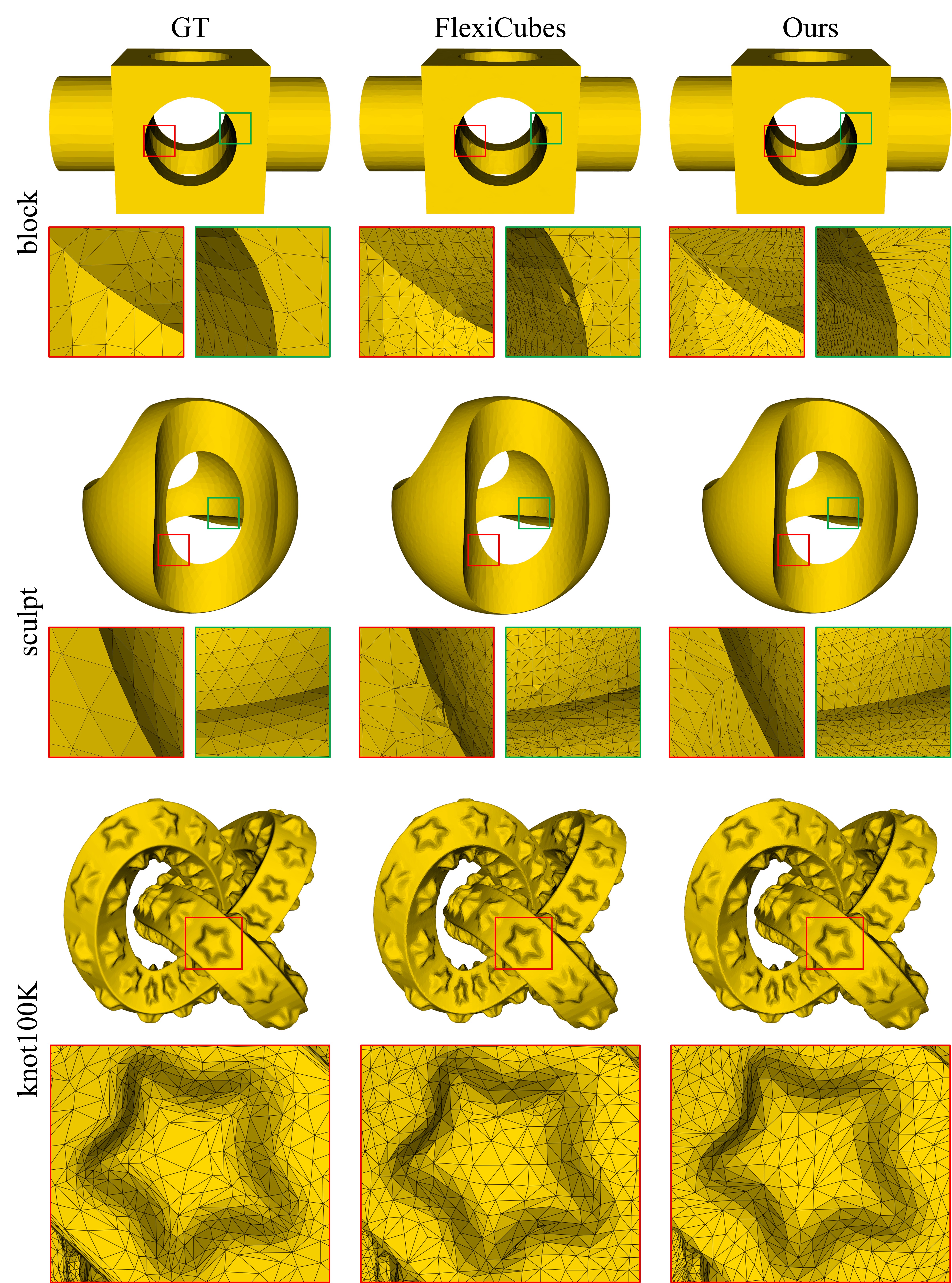} 
  \caption{Visual comparisons between our method and FlexiCubes on the Myles dataset.}
\end{figure}

\subsubsection{Evaluation on Myles Dataset}
We perform depth-supervised geometry-only reconstruction (i.e., without modeling appearance) on the Myles dataset to enable a fair and direct comparison with FlexiCubes. Our stage-1 optimization requires multi-view RGB inputs for topology prediction; we therefore synthesize 100-view RGB images at $1024 \times 1024$ resolution by rendering each ground-truth mesh using a single uniform vertex color. Our stage-2 optimization adopts the same random-view depth supervision ($2048 \times 2048$ resolution) as FlexiCubes. To ensure fairness, we tune our voxel size so that the total triangle count of our reconstructed mesh closely matches that of FlexiCubes. Quantitative results are summarized in Table 5; see Figure 12 for visual comparisons. 

For all three objects, the meshes produced by FlexiCubes contain self-intersections and fail the strict watertightness check, while our method consistently yields watertight outputs. Our method also achieves lower CD and higher F-score, indicating superior geometric accuracy. AR, RR, and SA denote the percentages of triangles whose aspect ratio exceeds 4, whose radius ratio exceeds 4, and whose smallest angle is below $10^{\circ}$, respectively; lower values indicate more uniform triangles. Although several definitions of AR and RR exist in the literature, we follow the PyVista \cite{pyvista} implementation. For the object \texttt{block}, FlexiCubes produces fewer sliver triangles, as reflected in the lower AR, RR, and SA percentages reported in Table 5; for other objects, our reconstructions exhibit more uniform triangles. 

Table 6 further compares the number of learnable parameters, memory usage, and training time. FlexiCubes is configured with the official open-source default settings; its relatively large batch size and high voxel resolution account for its high memory usage. Although our method requires more iterations, it uses two orders of magnitude fewer parameters than FlexiCubes at comparable triangle counts.

\begin{table*}[t]
  \caption{Quantitative ablation results on the object \texttt{bob}. The values of BE, NE, NV, and $\Delta\mathrm{CC}$ are zero for all ablations and are therefore omitted. Appendix Table 15 provides ablation results on other objects.}
  \label{table7}
  \centering
  \begin{tabular}{l|ccc|cc|c|ccc}
    \hline
    Ablation & PSNR$\uparrow$ & SSIM$\uparrow$ & LPIPS$\downarrow$ & CD ($\times 10^{-3}$)$\downarrow$ & F-score$\uparrow$ & SI (\%)$\downarrow$ & AR $>4$ (\%)$\downarrow$ & RR $>4$ (\%)$\downarrow$ & SA $<10^\circ$ (\%)$\downarrow$ \\
    \hline
    A. w/o A2&39.3815&0.9980&0.0041&0.3013&0.4152&0&3.7852&4.5694&3.3039 \\
    B. w/o A1&38.9075&0.9979&0.0043&0.3260&0.4022&0&18.4786&20.4349&16.9922 \\
    C. w/o A1, A2&38.9638&0.9979&0.0043&0.3310&0.4036&0&18.8664&20.8624&17.3150 \\
    D. w/o N2&39.4776&0.9980&0.0042&0.2971&0.4146&0.0849&0.8408&1.4807&0.4785 \\
    E. w/o N1&39.4931&0.9980&0.0041&0.2935&0.4183&0&0.6625&1.2202&0.4105 \\
    F. w/o N1, N2&38.8717&0.9978&0.0049&0.3053&0.3986&3.3407&0.8125&1.6788&0.3765 \\
    G. w/o All&38.3435&0.9977&0.0054&0.3446&0.3972&47.1774&16.0863&19.5261&13.2835 \\
    H. Full Model&39.5415&0.9980&0.0041&0.2938&0.4143&0&0.5917&1.1268&0.3595 \\
    \hline
\end{tabular}
\end{table*}

\subsection{Ablations}
Our rule-based conversion module (Section 4.3) enforces watertight patch stitching by construction. Omitting any of the three geometric substeps of this module would leave some BCPGs unpaired, introducing boundary edges and thus breaking the global watertightness of the mesh. Robustness results for this module are reported in Appendix A.5. In this ablation, we keep the conversion module unchanged so that the topology stays intact, thereby isolating the effect of the four stage-2 regularizers. Table 7 reports quantitative results. The four regularizers $\mathcal{L}_{area1}$, $\mathcal{L}_{area2}$, $\mathcal{L}_{normal1}$, and $\mathcal{L}_{normal2}$ are denoted as A1, A2, N1, and N2, respectively. 

The two area-based regularizers (A1 and A2) primarily control triangle uniformity; removing one or both of them increases the AR, RR, and SA percentages. Omitting N2 alone, or both N1 and N2, increases the SI percentage; removing N1 alone leaves SI unchanged for most objects. When all four regularizers are removed, triangles become severely degenerate and self-intersections proliferate, yielding an unstructured triangle set similar to that produced by 2D Triangle Splatting \cite{2DTriangleSplatting}. Ablation results are visualized in Figure 13. Ablating these regularizers does not introduce boundary edges, non-manifold edges, non-manifold vertices, or incorrect connected components. This behavior is expected because the optimization only updates the control-point positions and never alters patch triangulation or inter-patch connectivity. 

\begin{figure}[ht]
  \centering
  \includegraphics[width=\columnwidth]{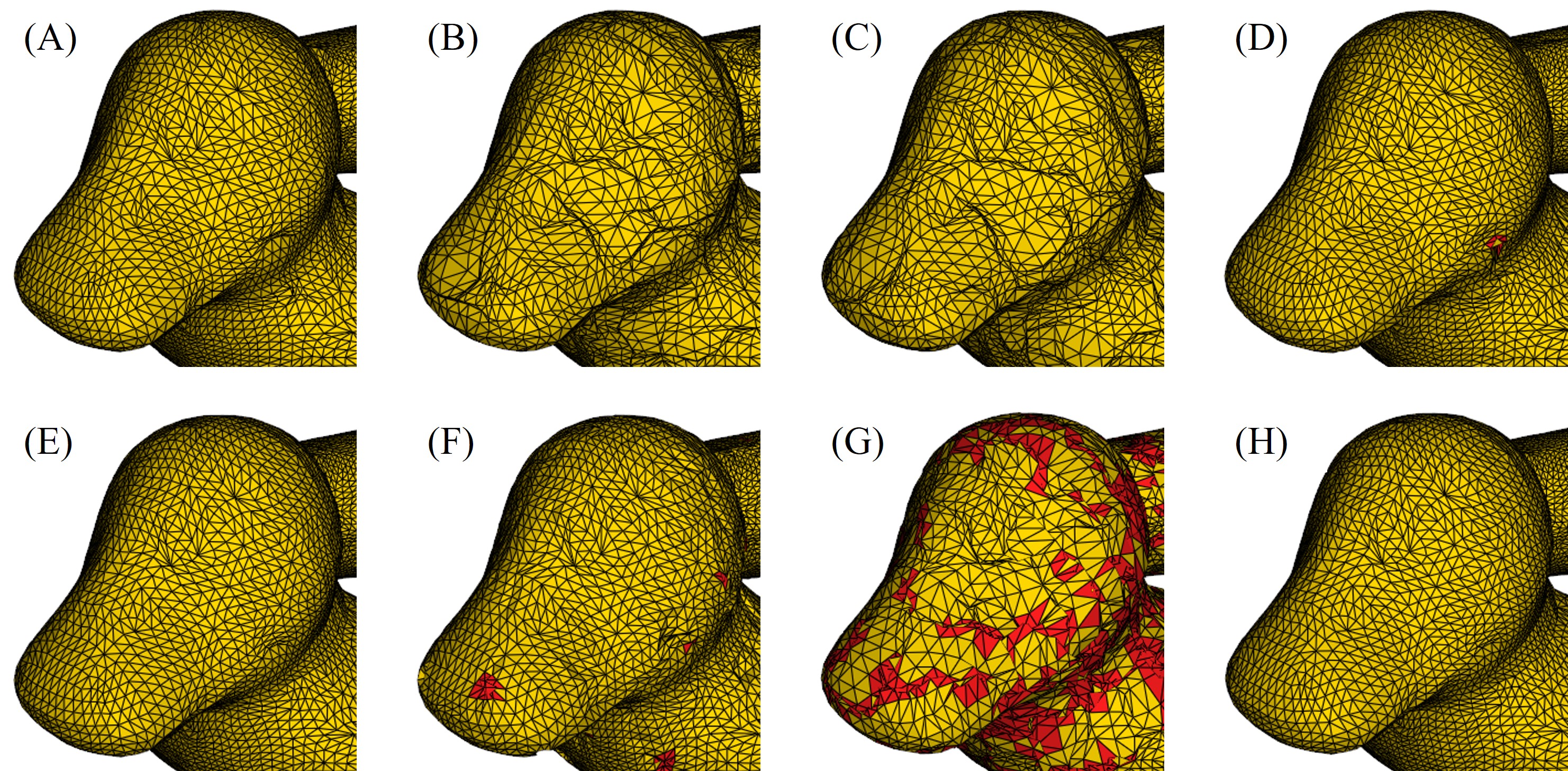} 
  \caption{Visualization of ablation results on the object \texttt{bob}. Self-intersecting triangles are highlighted in red.}
\end{figure}

\subsection{Failure Cases}
Despite strong overall performance, our method is limited by its geometric assumptions and by its sensitivity to hyperparameters. 

First, we assign exactly one B{\'e}zier patch to each occupied voxel. This requires the voxel size to be sufficiently small relative to the scale of the local geometric features of the target surface. An excessively large voxel size leads to two distinct problems: (i) thin closed structures may be broken into open surfaces after stitching (Figure 14); (ii) the mesh remains watertight but lacks fine geometric detail (Figure 15). Reducing the voxel size resolves these problems in most cases, but excessively small voxels increase the risk of conversion failure (Appendix A.5); Appendix Tables 9 and 11 provide guidance on suitable voxel sizes and recommended settings.

Second, our method relies on several hyperparameters, including Marching Cubes resolution, voxel size, and loss weights. Although we provide recommended parameter values, objects with extreme geometry---such as exceptionally thin structures, sharp features, and fine details---may still require manual tuning for optimal results. As illustrated in Figure 16, improperly selected loss weights can introduce self-intersections and localized surface bumpiness.

\begin{figure}[ht]
  \centering
  \includegraphics[scale=0.45]{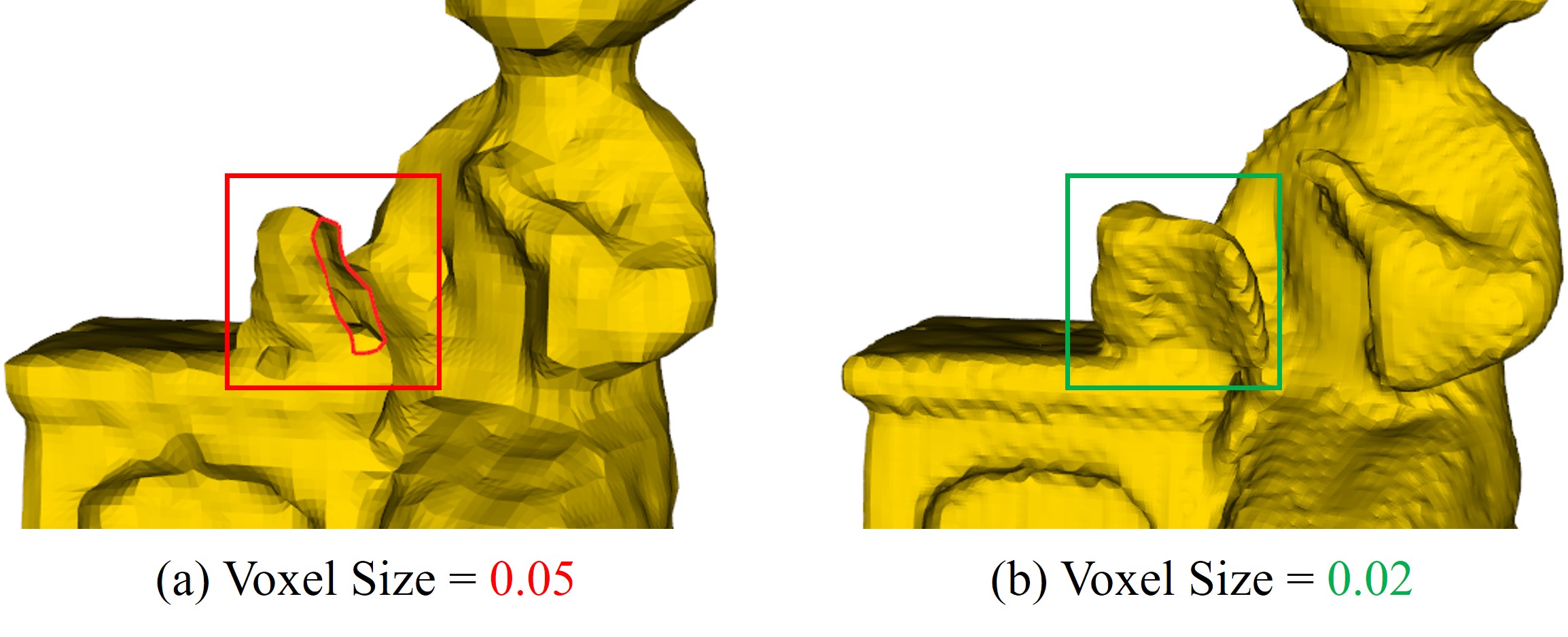} 
  \caption{Failure case 1. The thin structure in the ``book'' region becomes incomplete after stitching at a voxel size of 0.05; reducing the voxel size resolves this issue.}
\end{figure}

\begin{figure}[ht]
  \centering
  \includegraphics[scale=0.45]{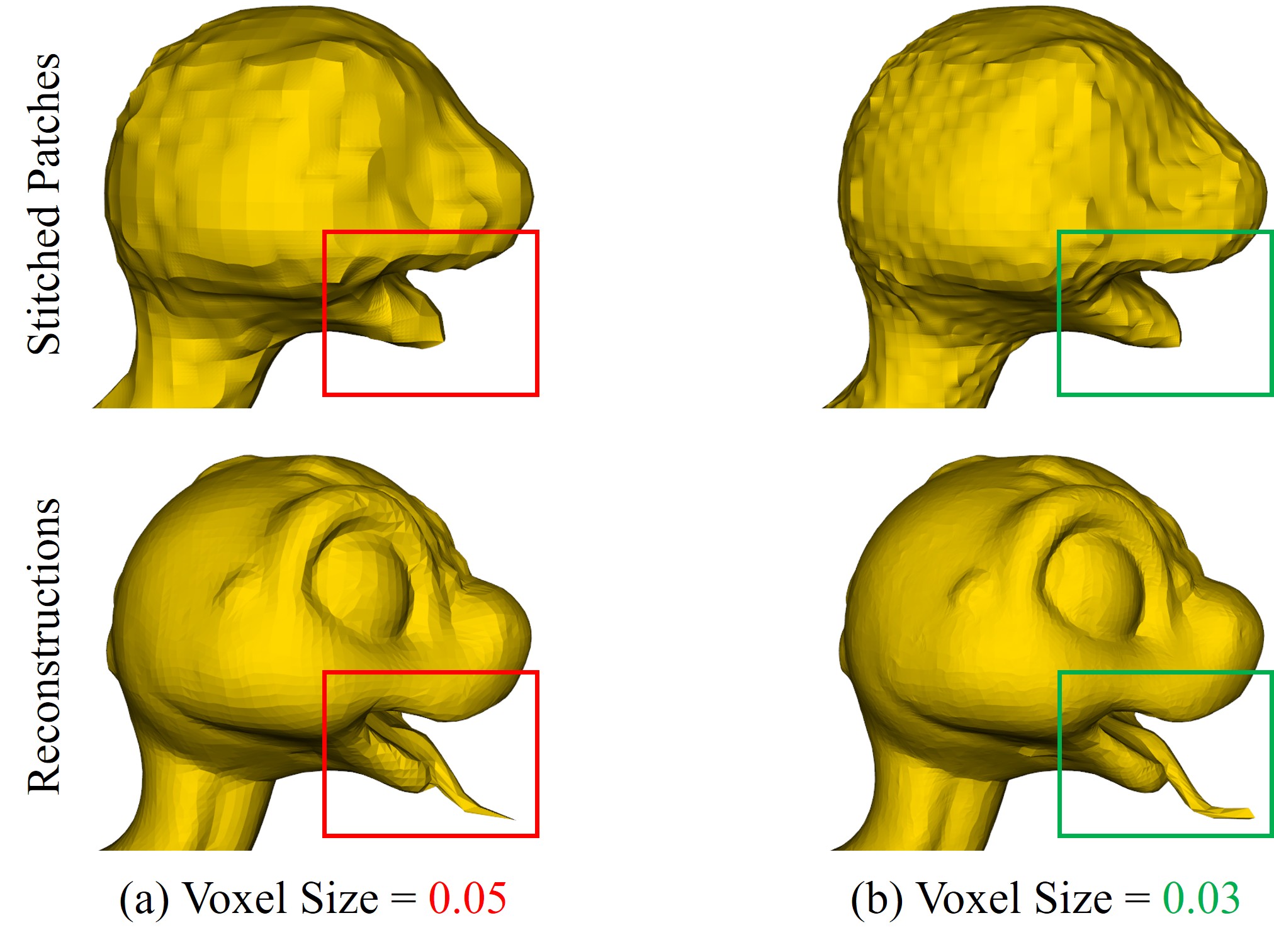}  
  \caption{Failure case 2. A voxel size of 0.05 is sufficient for watertight stitching, but the slender structure at the ``snake tongue'' requires a smaller voxel size for fine-detail reconstruction.}
\end{figure}

\begin{figure}[ht]
  \centering
  \includegraphics[scale=0.45]{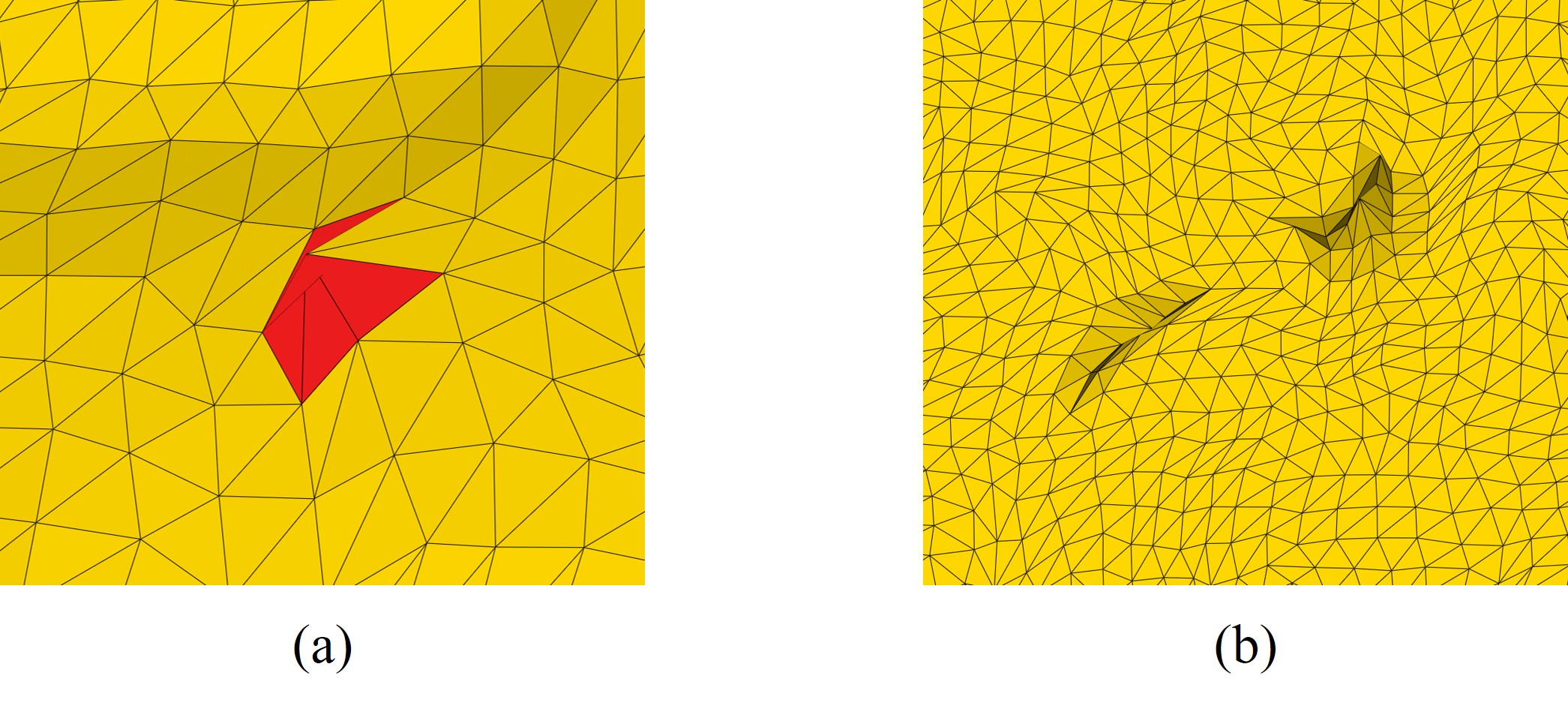} 
  \caption{Failure case 3. Inappropriate weights for the two normal-based regularizers cause the reconstruction to exhibit (a) self-intersections and (b) bumpy surfaces. See Appendix A.6 for recommended values.}
\end{figure}

\section{Conclusion}
In this work, we present a reliable solution for watertight mesh reconstruction from multi-view images. Our method combines sparse occupied voxels with differentiable B{\'e}zier patches to build an efficient, expressive 3D scene representation. We further introduce a rule-based conversion module that yields watertight surfaces by construction, thereby explicitly eliminating topological defects that frequently emerge in purely data-driven optimization pipelines. We additionally propose a suite of geometric regularizers tailored for our hybrid representation to enhance the reconstructed geometry. Experiments on our dataset and the Myles dataset validate that our method produces watertight meshes for all test objects and requires considerably less training time than existing mesh reconstruction baselines, while attaining competitive or superior reconstruction quality. 

\textit{Limitations.} Our method targets watertight object reconstruction and does not natively support open surfaces or unbounded scenes. It is also sensitive to hyperparameter choices; tuning may be required for unseen datasets, as discussed in Section 5.5. Moreover, we model appearance using an unlit texture-based representation, which simplifies rendering but limits our ability to handle complex materials and lighting conditions. 

In future work, we intend to extend our method to real-world captures and large-scale unbounded scenes by employing a multi-resolution voxel hierarchy for scalable scene representation and a physically based rendering pipeline for realistic material and lighting modeling.


\bibliographystyle{ACM-Reference-Format}
\bibliography{ovbp}


\begin{thebibliography}{51}


\ifx \showCODEN    \undefined \def \showCODEN     #1{\unskip}     \fi
\ifx \showISBNx    \undefined \def \showISBNx     #1{\unskip}     \fi
\ifx \showISBNxiii \undefined \def \showISBNxiii  #1{\unskip}     \fi
\ifx \showISSN     \undefined \def \showISSN      #1{\unskip}     \fi
\ifx \showLCCN     \undefined \def \showLCCN      #1{\unskip}     \fi
\ifx \shownote     \undefined \def \shownote      #1{#1}          \fi
\ifx \showarticletitle \undefined \def \showarticletitle #1{#1}   \fi
\ifx \showURL      \undefined \def \showURL       {\relax}        \fi
\providecommand\bibfield[2]{#2}
\providecommand\bibinfo[2]{#2}
\providecommand\natexlab[1]{#1}
\providecommand\showeprint[2][]{arXiv:#2}
\makeatletter
\@ifundefined{NAT@parse@date}{}{\let\NAT@parse@date@orig\NAT@parse@date}
\@ifundefined{NAT@parse@date}{}{\def\NAT@parse@date#1#2#3#4#5#6@@{\NAT@parse@date@orig#1#2#3#4#5#6@@\def\NAT@tempyear{0000}\def\NAT@tempexlab{{?}}\ifx\NAT@year\NAT@tempyear\ifx\NAT@exlab\NAT@tempexlab\def\NAT@date{[n.\,d.]}\else\edef\NAT@date{[n.\,d.]\NAT@exlab}\fi\fi}}
\makeatother

\bibitem[Botsch et~al\mbox{.}(2010)]%
        {Botsch:2010}
\bibfield{author}{\bibinfo{person}{Mario Botsch}, \bibinfo{person}{Leif Kobbelt}, \bibinfo{person}{Mark Pauly}, \bibinfo{person}{Pierre Alliez}, {and} \bibinfo{person}{Bruno Levy}.} \bibinfo{year}{2010}\natexlab{}.
\newblock \bibinfo{booktitle}{\emph{Polygon Mesh Processing}}.
\newblock \bibinfo{publisher}{{AK} Peters}.
\newblock


\bibitem[Chen et~al\mbox{.}(2025)]%
        {PGSR}
\bibfield{author}{\bibinfo{person}{Danpeng Chen}, \bibinfo{person}{Hai Li}, \bibinfo{person}{Weicai Ye}, \bibinfo{person}{Yifan Wang}, \bibinfo{person}{Weijian Xie}, \bibinfo{person}{Shangjin Zhai}, \bibinfo{person}{Nan Wang}, \bibinfo{person}{Haomin Liu}, \bibinfo{person}{Hujun Bao}, {and} \bibinfo{person}{Guofeng Zhang}.} \bibinfo{year}{2025}\natexlab{}.
\newblock \showarticletitle{PGSR: Planar-Based Gaussian Splatting for Efficient and High-Fidelity Surface Reconstruction}.
\newblock \bibinfo{journal}{\emph{IEEE Transactions on Visualization and Computer Graphics}} \bibinfo{volume}{31}, \bibinfo{number}{9} (\bibinfo{year}{2025}).
\newblock


\bibitem[Chen et~al\mbox{.}(2019)]%
        {DIB-R}
\bibfield{author}{\bibinfo{person}{Wenzheng Chen}, \bibinfo{person}{Huan Ling}, \bibinfo{person}{Jun Gao}, \bibinfo{person}{Edward Smith}, \bibinfo{person}{Jaakko Lehtinen}, \bibinfo{person}{Alec Jacobson}, {and} \bibinfo{person}{Sanja Fidler}.} \bibinfo{year}{2019}\natexlab{}.
\newblock \showarticletitle{Learning to Predict 3D Objects with an Interpolation-based Differentiable Renderer}. In \bibinfo{booktitle}{\emph{Advances in Neural Information Processing Systems}}, Vol.~\bibinfo{volume}{32}.
\newblock


\bibitem[Curless and Levoy(1996)]%
        {Curless:1996}
\bibfield{author}{\bibinfo{person}{Brian Curless} {and} \bibinfo{person}{Marc Levoy}.} \bibinfo{year}{1996}\natexlab{}.
\newblock \showarticletitle{A volumetric method for building complex models from range images}. In \bibinfo{booktitle}{\emph{Proceedings of the 23rd Annual Conference on Computer Graphics and Interactive Techniques}} \emph{(\bibinfo{series}{SIGGRAPH '96})}.
\newblock
\showISBNx{0897917464}


\bibitem[Dai et~al\mbox{.}(2024)]%
        {GaussianSurfels}
\bibfield{author}{\bibinfo{person}{Pinxuan Dai}, \bibinfo{person}{Jiamin Xu}, \bibinfo{person}{Wenxiang Xie}, \bibinfo{person}{Xinguo Liu}, \bibinfo{person}{Huamin Wang}, {and} \bibinfo{person}{Weiwei Xu}.} \bibinfo{year}{2024}\natexlab{}.
\newblock \showarticletitle{High-quality Surface Reconstruction using Gaussian Surfels}. In \bibinfo{booktitle}{\emph{ACM SIGGRAPH 2024 Conference Papers}} \emph{(\bibinfo{series}{SIGGRAPH '24})}. Article \bibinfo{articleno}{22}.
\newblock
\showISBNx{9798400705250}


\bibitem[Desbrun et~al\mbox{.}(1999)]%
        {Desbrun:1999}
\bibfield{author}{\bibinfo{person}{Mathieu Desbrun}, \bibinfo{person}{Mark Meyer}, \bibinfo{person}{Peter Schr{\"o}der}, {and} \bibinfo{person}{Alan~H. Barr}.} \bibinfo{year}{1999}\natexlab{}.
\newblock \showarticletitle{Implicit fairing of irregular meshes using diffusion and curvature flow}. In \bibinfo{booktitle}{\emph{Proceedings of the 26th Annual Conference on Computer Graphics and Interactive Techniques}} \emph{(\bibinfo{series}{SIGGRAPH '99})}.
\newblock
\showISBNx{0201485605}


\bibitem[Fan et~al\mbox{.}(2026a)]%
        {TopoSurfel}
\bibfield{author}{\bibinfo{person}{Chuanjin Fan}, \bibinfo{person}{Wenjie Chang}, \bibinfo{person}{Bohao Liao}, \bibinfo{person}{Yujia Chen}, \bibinfo{person}{Wenfei Yang}, {and} \bibinfo{person}{Tianzhu Zhang}.} \bibinfo{year}{2026}\natexlab{a}.
\newblock \showarticletitle{TopoSurfel: Closing the Loop between Gaussian Surfels and Meshes for Surface Reconstruction}.
\newblock \bibinfo{journal}{\emph{arXiv preprint arXiv:2608.20687}} (\bibinfo{year}{2026}).
\newblock


\bibitem[Fan et~al\mbox{.}(2026b)]%
        {ExMesh}
\bibfield{author}{\bibinfo{person}{Chuanjin Fan}, \bibinfo{person}{Lifan Wu}, \bibinfo{person}{Wenjie Chang}, \bibinfo{person}{Hanzhi Chang}, \bibinfo{person}{Wenfei Yang}, {and} \bibinfo{person}{Tianzhu Zhang}.} \bibinfo{year}{2026}\natexlab{b}.
\newblock \showarticletitle{ExMesh: Explicit Mesh Reconstruction with Topology Adaptation}. In \bibinfo{booktitle}{\emph{Proceedings of the IEEE/CVF Conference on Computer Vision and Pattern Recognition (CVPR)}}.
\newblock


\bibitem[Fridovich-Keil et~al\mbox{.}(2022)]%
        {Plenoxels}
\bibfield{author}{\bibinfo{person}{Sara Fridovich-Keil}, \bibinfo{person}{Alex Yu}, \bibinfo{person}{Matthew Tancik}, \bibinfo{person}{Qinhong Chen}, \bibinfo{person}{Benjamin Recht}, {and} \bibinfo{person}{Angjoo Kanazawa}.} \bibinfo{year}{2022}\natexlab{}.
\newblock \showarticletitle{Plenoxels: Radiance Fields Without Neural Networks}. In \bibinfo{booktitle}{\emph{Proceedings of the IEEE/CVF Conference on Computer Vision and Pattern Recognition (CVPR)}}.
\newblock


\bibitem[Fu et~al\mbox{.}(2025)]%
        {Fu:2025}
\bibfield{author}{\bibinfo{person}{Rao Fu}, \bibinfo{person}{Qian Li}, \bibinfo{person}{Cheng Wen}, \bibinfo{person}{Ning An}, {and} \bibinfo{person}{Fulin Tang}.} \bibinfo{year}{2025}\natexlab{}.
\newblock \showarticletitle{A Novel Framework for Learning Bézier Decomposition From 3D Point Clouds}.
\newblock \bibinfo{journal}{\emph{IEEE Trans. Cir. and Sys. for Video Technol.}} \bibinfo{volume}{35}, \bibinfo{number}{5} (\bibinfo{date}{May} \bibinfo{year}{2025}).
\newblock
\showISSN{1051-8215}


\bibitem[Goel et~al\mbox{.}(2022)]%
        {DS}
\bibfield{author}{\bibinfo{person}{Shubham Goel}, \bibinfo{person}{Georgia Gkioxari}, {and} \bibinfo{person}{Jitendra Malik}.} \bibinfo{year}{2022}\natexlab{}.
\newblock \showarticletitle{Differentiable Stereopsis: Meshes From Multiple Views Using Differentiable Rendering}. In \bibinfo{booktitle}{\emph{Proceedings of the IEEE/CVF Conference on Computer Vision and Pattern Recognition (CVPR)}}.
\newblock


\bibitem[Gropp et~al\mbox{.}(2020)]%
        {IGR}
\bibfield{author}{\bibinfo{person}{Amos Gropp}, \bibinfo{person}{Lior Yariv}, \bibinfo{person}{Niv Haim}, \bibinfo{person}{Matan Atzmon}, {and} \bibinfo{person}{Yaron Lipman}.} \bibinfo{year}{2020}\natexlab{}.
\newblock \showarticletitle{Implicit geometric regularization for learning shapes}. In \bibinfo{booktitle}{\emph{Proceedings of the 37th International Conference on Machine Learning}} \emph{(\bibinfo{series}{ICML'20})}. Article \bibinfo{articleno}{355}.
\newblock


\bibitem[Gu{\'e}don et~al\mbox{.}(2025)]%
        {MILo}
\bibfield{author}{\bibinfo{person}{Antoine Gu{\'e}don}, \bibinfo{person}{Diego Gomez}, \bibinfo{person}{Nissim Maruani}, \bibinfo{person}{Bingchen Gong}, \bibinfo{person}{George Drettakis}, {and} \bibinfo{person}{Maks Ovsjanikov}.} \bibinfo{year}{2025}\natexlab{}.
\newblock \showarticletitle{MILo: Mesh-In-the-Loop Gaussian Splatting for Detailed and Efficient Surface Reconstruction}.
\newblock \bibinfo{journal}{\emph{ACM Trans. Graph.}} \bibinfo{volume}{44}, \bibinfo{number}{6}, Article \bibinfo{articleno}{223} (\bibinfo{date}{Dec.} \bibinfo{year}{2025}).
\newblock
\showISSN{0730-0301}


\bibitem[Guo et~al\mbox{.}(2025)]%
        {TetSphereSplatting}
\bibfield{author}{\bibinfo{person}{Minghao Guo}, \bibinfo{person}{Bohan Wang}, \bibinfo{person}{Kaiming He}, {and} \bibinfo{person}{Wojciech Matusik}.} \bibinfo{year}{2025}\natexlab{}.
\newblock \showarticletitle{TetSphere Splatting: Representing High-Quality Geometry with Lagrangian Volumetric Meshes}. In \bibinfo{booktitle}{\emph{International Conference on Learning Representations}}, Vol.~\bibinfo{volume}{2025}.
\newblock


\bibitem[Hasselgren et~al\mbox{.}(2022)]%
        {NVDiffRecMC}
\bibfield{author}{\bibinfo{person}{Jon Hasselgren}, \bibinfo{person}{Nikolai Hofmann}, {and} \bibinfo{person}{Jacob Munkberg}.} \bibinfo{year}{2022}\natexlab{}.
\newblock \showarticletitle{Shape, Light, and Material Decomposition from Images using Monte Carlo Rendering and Denoising}. In \bibinfo{booktitle}{\emph{Advances in Neural Information Processing Systems}}, Vol.~\bibinfo{volume}{35}.
\newblock


\bibitem[Huang et~al\mbox{.}(2024)]%
        {2DGS}
\bibfield{author}{\bibinfo{person}{Binbin Huang}, \bibinfo{person}{Zehao Yu}, \bibinfo{person}{Anpei Chen}, \bibinfo{person}{Andreas Geiger}, {and} \bibinfo{person}{Shenghua Gao}.} \bibinfo{year}{2024}\natexlab{}.
\newblock \showarticletitle{2D Gaussian Splatting for Geometrically Accurate Radiance Fields}. In \bibinfo{booktitle}{\emph{ACM SIGGRAPH 2024 Conference Papers}} \emph{(\bibinfo{series}{SIGGRAPH '24})}. Article \bibinfo{articleno}{32}.
\newblock
\showISBNx{9798400705250}


\bibitem[Kerbl et~al\mbox{.}(2023)]%
        {3DGS}
\bibfield{author}{\bibinfo{person}{Bernhard Kerbl}, \bibinfo{person}{Georgios Kopanas}, \bibinfo{person}{Thomas Leimkuehler}, {and} \bibinfo{person}{George Drettakis}.} \bibinfo{year}{2023}\natexlab{}.
\newblock \showarticletitle{3D Gaussian Splatting for Real-Time Radiance Field Rendering}.
\newblock \bibinfo{journal}{\emph{ACM Trans. Graph.}} \bibinfo{volume}{42}, \bibinfo{number}{4}, Article \bibinfo{articleno}{139} (\bibinfo{date}{July} \bibinfo{year}{2023}).
\newblock
\showISSN{0730-0301}


\bibitem[Laine et~al\mbox{.}(2020)]%
        {NVdiffrast}
\bibfield{author}{\bibinfo{person}{Samuli Laine}, \bibinfo{person}{Janne Hellsten}, \bibinfo{person}{Tero Karras}, \bibinfo{person}{Yeongho Seol}, \bibinfo{person}{Jaakko Lehtinen}, {and} \bibinfo{person}{Timo Aila}.} \bibinfo{year}{2020}\natexlab{}.
\newblock \showarticletitle{Modular primitives for high-performance differentiable rendering}.
\newblock \bibinfo{journal}{\emph{ACM Trans. Graph.}} \bibinfo{volume}{39}, \bibinfo{number}{6}, Article \bibinfo{articleno}{194} (\bibinfo{date}{Nov.} \bibinfo{year}{2020}).
\newblock
\showISSN{0730-0301}


\bibitem[Li et~al\mbox{.}(2024)]%
        {Vox-Surf}
\bibfield{author}{\bibinfo{person}{Hai Li}, \bibinfo{person}{Xingrui Yang}, \bibinfo{person}{Hongjia Zhai}, \bibinfo{person}{Yuqian Liu}, \bibinfo{person}{Hujun Bao}, {and} \bibinfo{person}{Guofeng Zhang}.} \bibinfo{year}{2024}\natexlab{}.
\newblock \showarticletitle{Vox-Surf: Voxel-Based Implicit Surface Representation}.
\newblock \bibinfo{journal}{\emph{IEEE Transactions on Visualization and Computer Graphics}} \bibinfo{volume}{30}, \bibinfo{number}{3} (\bibinfo{year}{2024}).
\newblock


\bibitem[Li et~al\mbox{.}(2023)]%
        {Neuralangelo}
\bibfield{author}{\bibinfo{person}{Zhaoshuo Li}, \bibinfo{person}{Thomas Müller}, \bibinfo{person}{Alex Evans}, \bibinfo{person}{Russell~H. Taylor}, \bibinfo{person}{Mathias Unberath}, \bibinfo{person}{Ming-Yu Liu}, {and} \bibinfo{person}{Chen-Hsuan Lin}.} \bibinfo{year}{2023}\natexlab{}.
\newblock \showarticletitle{Neuralangelo: High-Fidelity Neural Surface Reconstruction}. In \bibinfo{booktitle}{\emph{2023 IEEE/CVF Conference on Computer Vision and Pattern Recognition (CVPR)}}.
\newblock


\bibitem[Liu et~al\mbox{.}(2019)]%
        {SoftRas}
\bibfield{author}{\bibinfo{person}{Shichen Liu}, \bibinfo{person}{Weikai Chen}, \bibinfo{person}{Tianye Li}, {and} \bibinfo{person}{Hao Li}.} \bibinfo{year}{2019}\natexlab{}.
\newblock \showarticletitle{Soft Rasterizer: A Differentiable Renderer for Image-Based 3D Reasoning}. In \bibinfo{booktitle}{\emph{2019 IEEE/CVF International Conference on Computer Vision (ICCV)}}.
\newblock


\bibitem[Lorensen and Cline(1987)]%
        {MarchingCubes}
\bibfield{author}{\bibinfo{person}{William~E. Lorensen} {and} \bibinfo{person}{Harvey~E. Cline}.} \bibinfo{year}{1987}\natexlab{}.
\newblock \showarticletitle{Marching cubes: A high resolution 3D surface construction algorithm}.
\newblock \bibinfo{journal}{\emph{SIGGRAPH Comput. Graph.}} \bibinfo{volume}{21}, \bibinfo{number}{4} (\bibinfo{date}{Aug.} \bibinfo{year}{1987}).
\newblock
\showISSN{0097-8930}


\bibitem[Mildenhall et~al\mbox{.}(2021)]%
        {NeRF}
\bibfield{author}{\bibinfo{person}{Ben Mildenhall}, \bibinfo{person}{Pratul~P. Srinivasan}, \bibinfo{person}{Matthew Tancik}, \bibinfo{person}{Jonathan~T. Barron}, \bibinfo{person}{Ravi Ramamoorthi}, {and} \bibinfo{person}{Ren Ng}.} \bibinfo{year}{2021}\natexlab{}.
\newblock \showarticletitle{NeRF: representing scenes as neural radiance fields for view synthesis}.
\newblock \bibinfo{journal}{\emph{Commun. ACM}} \bibinfo{volume}{65}, \bibinfo{number}{1} (\bibinfo{date}{Dec.} \bibinfo{year}{2021}).
\newblock
\showISSN{0001-0782}


\bibitem[M{\"u}ller et~al\mbox{.}(2022)]%
        {InstantNGP}
\bibfield{author}{\bibinfo{person}{Thomas M{\"u}ller}, \bibinfo{person}{Alex Evans}, \bibinfo{person}{Christoph Schied}, {and} \bibinfo{person}{Alexander Keller}.} \bibinfo{year}{2022}\natexlab{}.
\newblock \showarticletitle{Instant neural graphics primitives with a multiresolution hash encoding}.
\newblock \bibinfo{journal}{\emph{ACM Trans. Graph.}} \bibinfo{volume}{41}, \bibinfo{number}{4}, Article \bibinfo{articleno}{102} (\bibinfo{date}{July} \bibinfo{year}{2022}).
\newblock
\showISSN{0730-0301}


\bibitem[Munkberg et~al\mbox{.}(2022)]%
        {NVDiffRec}
\bibfield{author}{\bibinfo{person}{Jacob Munkberg}, \bibinfo{person}{Jon Hasselgren}, \bibinfo{person}{Tianchang Shen}, \bibinfo{person}{Jun Gao}, \bibinfo{person}{Wenzheng Chen}, \bibinfo{person}{Alex Evans}, \bibinfo{person}{Thomas M\"uller}, {and} \bibinfo{person}{Sanja Fidler}.} \bibinfo{year}{2022}\natexlab{}.
\newblock \showarticletitle{Extracting Triangular 3D Models, Materials, and Lighting From Images}. In \bibinfo{booktitle}{\emph{Proceedings of the IEEE/CVF Conference on Computer Vision and Pattern Recognition (CVPR)}}.
\newblock


\bibitem[Muntoni and Cignoni(2021)]%
        {pymeshlab}
\bibfield{author}{\bibinfo{person}{Alessandro Muntoni} {and} \bibinfo{person}{Paolo Cignoni}.} \bibinfo{year}{2021}\natexlab{}.
\newblock \bibinfo{booktitle}{\emph{PyMeshLab}}.
\newblock
\urldef\tempurl%
\url{https://github.com/cnr-isti-vclab/PyMeshLab}
\showURL{%
\tempurl}


\bibitem[Myles et~al\mbox{.}(2014)]%
        {Myles:2014}
\bibfield{author}{\bibinfo{person}{Ashish Myles}, \bibinfo{person}{Nico Pietroni}, {and} \bibinfo{person}{Denis Zorin}.} \bibinfo{year}{2014}\natexlab{}.
\newblock \showarticletitle{Robust field-aligned global parametrization}.
\newblock \bibinfo{journal}{\emph{ACM Trans. Graph.}} \bibinfo{volume}{33}, \bibinfo{number}{4}, Article \bibinfo{articleno}{135} (\bibinfo{date}{July} \bibinfo{year}{2014}).
\newblock
\showISSN{0730-0301}


\bibitem[Nealen et~al\mbox{.}(2006)]%
        {Laplacian:2006}
\bibfield{author}{\bibinfo{person}{Andrew Nealen}, \bibinfo{person}{Takeo Igarashi}, \bibinfo{person}{Olga Sorkine}, {and} \bibinfo{person}{Marc Alexa}.} \bibinfo{year}{2006}\natexlab{}.
\newblock \showarticletitle{Laplacian mesh optimization} \emph{(\bibinfo{series}{GRAPHITE '06})}.
\newblock
\showISBNx{1595935649}


\bibitem[Newcombe et~al\mbox{.}(2011)]%
        {KinectFusion}
\bibfield{author}{\bibinfo{person}{Richard~A. Newcombe}, \bibinfo{person}{Shahram Izadi}, \bibinfo{person}{Otmar Hilliges}, \bibinfo{person}{David Molyneaux}, \bibinfo{person}{David Kim}, \bibinfo{person}{Andrew~J. Davison}, \bibinfo{person}{Pushmeet Kohi}, \bibinfo{person}{Jamie Shotton}, \bibinfo{person}{Steve Hodges}, {and} \bibinfo{person}{Andrew Fitzgibbon}.} \bibinfo{year}{2011}\natexlab{}.
\newblock \showarticletitle{KinectFusion: Real-time dense surface mapping and tracking}. In \bibinfo{booktitle}{\emph{2011 10th IEEE International Symposium on Mixed and Augmented Reality}}.
\newblock


\bibitem[Ravi et~al\mbox{.}(2020)]%
        {PyTorch3D}
\bibfield{author}{\bibinfo{person}{Nikhila Ravi}, \bibinfo{person}{Jeremy Reizenstein}, \bibinfo{person}{David Novotny}, \bibinfo{person}{Taylor Gordon}, \bibinfo{person}{Wan-Yen Lo}, \bibinfo{person}{Justin Johnson}, {and} \bibinfo{person}{Georgia Gkioxari}.} \bibinfo{year}{2020}\natexlab{}.
\newblock \showarticletitle{Accelerating 3D Deep Learning with PyTorch3D}.
\newblock \bibinfo{journal}{\emph{arXiv:2007.08501}} (\bibinfo{year}{2020}).
\newblock


\bibitem[Ren et~al\mbox{.}(2026)]%
        {FastGS}
\bibfield{author}{\bibinfo{person}{Shiwei Ren}, \bibinfo{person}{Tianci Wen}, \bibinfo{person}{Yongchun Fang}, {and} \bibinfo{person}{Biao Lu}.} \bibinfo{year}{2026}\natexlab{}.
\newblock \showarticletitle{FastGS: Training 3D Gaussian Splatting in 100 Seconds}. In \bibinfo{booktitle}{\emph{Proceedings of the IEEE/CVF Conference on Computer Vision and Pattern Recognition (CVPR)}}.
\newblock


\bibitem[Sharma et~al\mbox{.}(2020)]%
        {ParSeNet}
\bibfield{author}{\bibinfo{person}{Gopal Sharma}, \bibinfo{person}{Difan Liu}, \bibinfo{person}{Subhransu Maji}, \bibinfo{person}{Evangelos Kalogerakis}, \bibinfo{person}{Siddhartha Chaudhuri}, {and} \bibinfo{person}{Radom{\'i}r M{\v e}ch}.} \bibinfo{year}{2020}\natexlab{}.
\newblock \showarticletitle{ParSeNet: A Parametric Surface Fitting Network for 3D Point Clouds}. In \bibinfo{booktitle}{\emph{Computer Vision - ECCV 2020: 16th European Conference, Glasgow, UK, August 23-28, 2020, Proceedings, Part VII}}.
\newblock
\showISBNx{978-3-030-58570-9}


\bibitem[Shen et~al\mbox{.}(2021)]%
        {DMTet}
\bibfield{author}{\bibinfo{person}{Tianchang Shen}, \bibinfo{person}{Jun Gao}, \bibinfo{person}{Kangxue Yin}, \bibinfo{person}{Ming-Yu Liu}, {and} \bibinfo{person}{Sanja Fidler}.} \bibinfo{year}{2021}\natexlab{}.
\newblock \showarticletitle{Deep Marching Tetrahedra: a Hybrid Representation for High-Resolution 3D Shape Synthesis}. In \bibinfo{booktitle}{\emph{Advances in Neural Information Processing Systems}}, Vol.~\bibinfo{volume}{34}.
\newblock


\bibitem[Shen et~al\mbox{.}(2023)]%
        {FlexiCubes}
\bibfield{author}{\bibinfo{person}{Tianchang Shen}, \bibinfo{person}{Jacob Munkberg}, \bibinfo{person}{Jon Hasselgren}, \bibinfo{person}{Kangxue Yin}, \bibinfo{person}{Zian Wang}, \bibinfo{person}{Wenzheng Chen}, \bibinfo{person}{Zan Gojcic}, \bibinfo{person}{Sanja Fidler}, \bibinfo{person}{Nicholas Sharp}, {and} \bibinfo{person}{Jun Gao}.} \bibinfo{year}{2023}\natexlab{}.
\newblock \showarticletitle{Flexible Isosurface Extraction for Gradient-Based Mesh Optimization}.
\newblock \bibinfo{journal}{\emph{ACM Trans. Graph.}} \bibinfo{volume}{42}, \bibinfo{number}{4}, Article \bibinfo{articleno}{37} (\bibinfo{date}{July} \bibinfo{year}{2023}).
\newblock
\showISSN{0730-0301}


\bibitem[Sheng et~al\mbox{.}(2026)]%
        {2DTriangleSplatting}
\bibfield{author}{\bibinfo{person}{Kaifeng Sheng}, \bibinfo{person}{Zheng Zhou}, \bibinfo{person}{Yingliang Peng}, {and} \bibinfo{person}{Qianwei Wang}.} \bibinfo{year}{2026}\natexlab{}.
\newblock \showarticletitle{2D Triangle Splatting for Direct Differentiable Mesh Training}. In \bibinfo{booktitle}{\emph{Proceedings of the IEEE/CVF Conference on Computer Vision and Pattern Recognition (CVPR) Findings}}.
\newblock


\bibitem[Stutz(2017)]%
        {Stutz:2017}
\bibfield{author}{\bibinfo{person}{David Stutz}.} \bibinfo{year}{2017}\natexlab{}.
\newblock \bibinfo{title}{Learning Shape Completion from Bounding Boxes with CAD Shape Priors}.
\newblock \bibinfo{howpublished}{Master Thesis, RWTH Aachen University, Germany}.
\newblock


\bibitem[Sullivan and Kaszynski(2019)]%
        {pyvista}
\bibfield{author}{\bibinfo{person}{Bane Sullivan} {and} \bibinfo{person}{Alexander Kaszynski}.} \bibinfo{year}{2019}\natexlab{}.
\newblock \showarticletitle{PyVista: 3D plotting and mesh analysis through a streamlined interface for the Visualization Toolkit (VTK)}.
\newblock \bibinfo{journal}{\emph{Journal of Open Source Software}} \bibinfo{volume}{4}, \bibinfo{number}{37} (\bibinfo{date}{May} \bibinfo{year}{2019}).
\newblock
\urldef\tempurl%
\url{https://github.com/pyvista/pyvista}
\showURL{%
\tempurl}


\bibitem[Sun et~al\mbox{.}(2022)]%
        {DVGO}
\bibfield{author}{\bibinfo{person}{Cheng Sun}, \bibinfo{person}{Min Sun}, {and} \bibinfo{person}{Hwann-Tzong Chen}.} \bibinfo{year}{2022}\natexlab{}.
\newblock \showarticletitle{Direct Voxel Grid Optimization: Super-fast Convergence for Radiance Fields Reconstruction}. In \bibinfo{booktitle}{\emph{2022 IEEE/CVF Conference on Computer Vision and Pattern Recognition (CVPR)}}.
\newblock


\bibitem[Tang et~al\mbox{.}(2023)]%
        {NeRF2Mesh}
\bibfield{author}{\bibinfo{person}{Jiaxiang Tang}, \bibinfo{person}{Hang Zhou}, \bibinfo{person}{Xiaokang Chen}, \bibinfo{person}{Tianshu Hu}, \bibinfo{person}{Errui Ding}, \bibinfo{person}{Jingdong Wang}, {and} \bibinfo{person}{Gang Zeng}.} \bibinfo{year}{2023}\natexlab{}.
\newblock \showarticletitle{Delicate Textured Mesh Recovery from NeRF via Adaptive Surface Refinement}. In \bibinfo{booktitle}{\emph{Proceedings of the IEEE/CVF International Conference on Computer Vision (ICCV)}}.
\newblock


\bibitem[Tsang et~al\mbox{.}(2024)]%
        {Kaolin}
\bibfield{author}{\bibinfo{person}{Clement~Fuji Tsang}, \bibinfo{person}{Maria Shugrina}, \bibinfo{person}{Jean-Francois Lafleche}, \bibinfo{person}{Or Perel}, \bibinfo{person}{Charles Loop}, \bibinfo{person}{Towaki Takikawa}, \bibinfo{person}{Vismay Modi}, \bibinfo{person}{Alexander Zook}, \bibinfo{person}{Jiehan Wang}, \bibinfo{person}{Wenzheng Chen}, \bibinfo{person}{Tianchang Shen}, \bibinfo{person}{Jun Gao}, \bibinfo{person}{Krishna~Murthy Jatavallabhula}, \bibinfo{person}{Edward Smith}, \bibinfo{person}{Artem Rozantsev}, \bibinfo{person}{Sanja Fidler}, \bibinfo{person}{Gavriel State}, \bibinfo{person}{Jason Gorski}, \bibinfo{person}{Tommy Xiang}, \bibinfo{person}{Jianing Li}, \bibinfo{person}{Michael Li}, {and} \bibinfo{person}{Rev Lebaredian}.} \bibinfo{year}{2024}\natexlab{}.
\newblock \bibinfo{booktitle}{\emph{Kaolin: A PyTorch Library for Accelerating 3D Deep Learning Research}}.
\newblock
\urldef\tempurl%
\url{https://github.com/NVIDIAGameWorks/kaolin}
\showURL{%
\tempurl}


\bibitem[Wang et~al\mbox{.}(2021)]%
        {NeuS}
\bibfield{author}{\bibinfo{person}{Peng Wang}, \bibinfo{person}{Lingjie Liu}, \bibinfo{person}{Yuan Liu}, \bibinfo{person}{Christian Theobalt}, \bibinfo{person}{Taku Komura}, {and} \bibinfo{person}{Wenping Wang}.} \bibinfo{year}{2021}\natexlab{}.
\newblock \showarticletitle{NeuS: Learning Neural Implicit Surfaces by Volume Rendering for Multi-view Reconstruction}. In \bibinfo{booktitle}{\emph{Advances in Neural Information Processing Systems}}, Vol.~\bibinfo{volume}{34}.
\newblock


\bibitem[Wang et~al\mbox{.}(2023)]%
        {NeuS2}
\bibfield{author}{\bibinfo{person}{Yiming Wang}, \bibinfo{person}{Qin Han}, \bibinfo{person}{Marc Habermann}, \bibinfo{person}{Kostas Daniilidis}, \bibinfo{person}{Christian Theobalt}, {and} \bibinfo{person}{Lingjie Liu}.} \bibinfo{year}{2023}\natexlab{}.
\newblock \showarticletitle{NeuS2: Fast Learning of Neural Implicit Surfaces for Multi-view Reconstruction}. In \bibinfo{booktitle}{\emph{2023 IEEE/CVF International Conference on Computer Vision (ICCV)}}.
\newblock


\bibitem[Wei et~al\mbox{.}(2025)]%
        {NeuManifold}
\bibfield{author}{\bibinfo{person}{Xinyue Wei}, \bibinfo{person}{Fanbo Xiang}, \bibinfo{person}{Sai Bi}, \bibinfo{person}{Anpei Chen}, \bibinfo{person}{Kalyan Sunkavalli}, \bibinfo{person}{Zexiang Xu}, {and} \bibinfo{person}{Hao Su}.} \bibinfo{year}{2025}\natexlab{}.
\newblock \showarticletitle{NeuManifold: Neural Watertight Manifold Reconstruction with Efficient and High-Quality Rendering Support}. In \bibinfo{booktitle}{\emph{2025 IEEE/CVF Winter Conference on Applications of Computer Vision (WACV)}}.
\newblock


\bibitem[Worchel and Alexa(2023)]%
        {Worchel:2023}
\bibfield{author}{\bibinfo{person}{Markus Worchel} {and} \bibinfo{person}{Marc Alexa}.} \bibinfo{year}{2023}\natexlab{}.
\newblock \showarticletitle{Differentiable Rendering of Parametric Geometry}.
\newblock \bibinfo{journal}{\emph{ACM Trans. Graph.}} \bibinfo{volume}{42}, \bibinfo{number}{6}, Article \bibinfo{articleno}{232} (\bibinfo{date}{Dec.} \bibinfo{year}{2023}).
\newblock
\showISSN{0730-0301}


\bibitem[Worchel et~al\mbox{.}(2022)]%
        {NDS}
\bibfield{author}{\bibinfo{person}{Markus Worchel}, \bibinfo{person}{Rodrigo Diaz}, \bibinfo{person}{Weiwen Hu}, \bibinfo{person}{Oliver Schreer}, \bibinfo{person}{Ingo Feldmann}, {and} \bibinfo{person}{Peter Eisert}.} \bibinfo{year}{2022}\natexlab{}.
\newblock \showarticletitle{Multi-View Mesh Reconstruction With Neural Deferred Shading}. In \bibinfo{booktitle}{\emph{Proceedings of the IEEE/CVF Conference on Computer Vision and Pattern Recognition (CVPR)}}.
\newblock


\bibitem[Yang et~al\mbox{.}(2025)]%
        {IMLS-Splatting}
\bibfield{author}{\bibinfo{person}{Kaizhi Yang}, \bibinfo{person}{Liu Dai}, \bibinfo{person}{Isabella Liu}, \bibinfo{person}{Xiaoshuai Zhang}, \bibinfo{person}{Xiaoyan Sun}, \bibinfo{person}{Xuejin Chen}, \bibinfo{person}{Zexiang Xu}, {and} \bibinfo{person}{Hao Su}.} \bibinfo{year}{2025}\natexlab{}.
\newblock \showarticletitle{IMLS-Splatting: Efficient Mesh Reconstruction from Multi-view Images via Point Representation}.
\newblock \bibinfo{journal}{\emph{ACM Trans. Graph.}} \bibinfo{volume}{44}, \bibinfo{number}{4}, Article \bibinfo{articleno}{83} (\bibinfo{date}{July} \bibinfo{year}{2025}).
\newblock
\showISSN{0730-0301}


\bibitem[Yariv et~al\mbox{.}(2021)]%
        {VolSDF}
\bibfield{author}{\bibinfo{person}{Lior Yariv}, \bibinfo{person}{Jiatao Gu}, \bibinfo{person}{Yoni Kasten}, {and} \bibinfo{person}{Yaron Lipman}.} \bibinfo{year}{2021}\natexlab{}.
\newblock \showarticletitle{Volume Rendering of Neural Implicit Surfaces}. In \bibinfo{booktitle}{\emph{Advances in Neural Information Processing Systems}}, Vol.~\bibinfo{volume}{34}.
\newblock


\bibitem[Yariv et~al\mbox{.}(2020)]%
        {IDR}
\bibfield{author}{\bibinfo{person}{Lior Yariv}, \bibinfo{person}{Yoni Kasten}, \bibinfo{person}{Dror Moran}, \bibinfo{person}{Meirav Galun}, \bibinfo{person}{Matan Atzmon}, \bibinfo{person}{Basri Ronen}, {and} \bibinfo{person}{Yaron Lipman}.} \bibinfo{year}{2020}\natexlab{}.
\newblock \showarticletitle{Multiview Neural Surface Reconstruction by Disentangling Geometry and Appearance}. In \bibinfo{booktitle}{\emph{Advances in Neural Information Processing Systems}}, Vol.~\bibinfo{volume}{33}.
\newblock


\bibitem[Zhang et~al\mbox{.}(2026a)]%
        {RaDe-GS}
\bibfield{author}{\bibinfo{person}{Baowen Zhang}, \bibinfo{person}{Chuan Fang}, \bibinfo{person}{Rakesh Shrestha}, \bibinfo{person}{Yixun Liang}, \bibinfo{person}{Xiao-Xiao Long}, {and} \bibinfo{person}{Ping Tan}.} \bibinfo{year}{2026}\natexlab{a}.
\newblock \showarticletitle{RaDe-GS: Rasterizing Depth in Gaussian Splatting}.
\newblock \bibinfo{journal}{\emph{ACM Trans. Graph.}} \bibinfo{volume}{45}, \bibinfo{number}{2}, Article \bibinfo{articleno}{19} (\bibinfo{date}{March} \bibinfo{year}{2026}).
\newblock
\showISSN{0730-0301}


\bibitem[Zhang et~al\mbox{.}(2026b)]%
        {GGGS}
\bibfield{author}{\bibinfo{person}{Baowen Zhang}, \bibinfo{person}{Chenxing Jiang}, \bibinfo{person}{Heng Li}, \bibinfo{person}{Shaojie Shen}, {and} \bibinfo{person}{Ping Tan}.} \bibinfo{year}{2026}\natexlab{b}.
\newblock \showarticletitle{Geometry-Grounded Gaussian Splatting}.
\newblock \bibinfo{journal}{\emph{arXiv preprint arXiv:2601.17835}} (\bibinfo{year}{2026}).
\newblock


\bibitem[Zhang et~al\mbox{.}(2021)]%
        {NeRS}
\bibfield{author}{\bibinfo{person}{Jason Zhang}, \bibinfo{person}{Gengshan Yang}, \bibinfo{person}{Shubham Tulsiani}, {and} \bibinfo{person}{Deva Ramanan}.} \bibinfo{year}{2021}\natexlab{}.
\newblock \showarticletitle{NeRS: Neural Reflectance Surfaces for Sparse-view 3D Reconstruction in the Wild}. In \bibinfo{booktitle}{\emph{Advances in Neural Information Processing Systems}}, Vol.~\bibinfo{volume}{34}.
\newblock


\end{thebibliography}

\newpage
\appendix
\section{Details on Our Method}
\subsection{Our Dataset}
We construct a synthetic dataset for watertight object reconstruction that covers a variety of shapes, appearances, and topological characteristics, as summarized in Table 8.

\begin{table}[ht]
  \caption{Characteristics of each object in our dataset.} 
  \label{table8}
  \centering
  \scriptsize 
  \begin{tabular}{lllc}
    \hline
    Object & Shape & Appearance & Genus \\
    \hline
    bob	& A duck-shaped swimming ring & A regular speckled texture & 1 \\
    figurine	& A snake figurine with thin structures & A high-frequency texture & 2 \\
    girl & A 3D-scanned character model & A realistic texture & 0 \\
    mask & An ancient mask with a thin shell & A realistic texture & 5 \\
    r-horse & A rocking horse with thin structures & A wooden texture & 4 \\
    rock & A complex polyhedron with sharp edges & A high-frequency texture & 0 \\
    spot & A smooth cow-shaped surface & A low-frequency texture & 0 \\
    \hline
\end{tabular}
\end{table}

\subsection{Patch Initialization}
We instantiate exactly one bicubic B{\'e}zier patch per occupied voxel. A bicubic B{\'e}zier patch has 16 control points and is initialized as follows. A preliminary isotropic remeshing procedure ensures that every occupied voxel contains at least three non-collinear triangle vertices, so that the plane-fitting step below is well-defined.

\begin{enumerate}
\item A plane is fitted to all triangle vertices within the patch's host voxel using principal component analysis. 
\item The intersection points of this plane with the faces of the host voxel are computed. 
\item Among all candidate intersection points, we select the four points whose convex hull has the largest area, and order them along the convex hull boundary to serve as the four corner control points (CCPs) of the patch. If only three intersections are available, we duplicate the third point to form a set of four CCPs.
\item Bilinear interpolation of these four CCPs yields all 16 control points arranged in a $4 \times 4$ grid.
\end{enumerate}

\subsection{Patch Culling}
The three main patch culling rules are as follows. Further implementation details are available in our accompanying open-source code.

\textit{Visibility-based Culling}. For each patch, we count the training views in which it is visible. Patches whose visibility count falls below a threshold are removed. 

\textit{Connectivity-based Culling}. We define \textit{connectivity} as the number of paired BCPGs for each patch. Connectivity is computed through a preliminary run of the stitching rules. We then remove patches with connectivity below 3; these patches typically correspond to isolated islands or noisy regions in the coarse mesh. 

\textit{Redundancy-based Culling}. We call two patches \textit{counterparts} if their host voxels are at a Manhattan distance of 1 in voxel-index space and their normals have a high cosine similarity. For each patch $\Gamma_{p}$, we measure the cosine similarity between its unit normal $\hat{\mathbf{N}}_{p}=\mathbf{N}_{p}/ \lVert \mathbf{N}_{p} \rVert$ and the three coordinate axes to determine whether it is redundant with respect to its counterparts. The redundancy rules are as follows. 
\begin{itemize}
\item If $\hat{\mathbf{N}}_{p}$ is close to only one coordinate axis and the counterpart patch $\Gamma_{q}$ along that axis exists, and if $\hat{\mathbf{N}}_{q}$ is also close to that axis, then one of $\Gamma_{p}$ and $\Gamma_{q}$ is redundant; we remove one of them based on their respective connectivity and normal compatibility with other neighboring patches.
\item If $\hat{\mathbf{N}}_{p}$ is close to exactly two coordinate axes and the counterparts along both axes exist, then $\Gamma_{p}$ is deemed redundant and removed.
\item If $\hat{\mathbf{N}}_{p}$ is not close to any of the three coordinate axes and the counterparts along all three axes exist, then $\Gamma_{p}$ is deemed redundant and removed because its three counterparts jointly cover the same region.
\end{itemize}

\subsection{Patch Stitching}
The order in which the stitching rules are applied is summarized in Algorithm 1; a rule may be re-applied with relaxed thresholds to handle remaining unpaired BCPGs. For all experiments in Section 5, we set $TH_{edge}$, $TH_{face}$, and $TH_{face}^L$ to 0.3, 0.25, and 0.5 times the voxel size, respectively; we set $TH_{os}$, $TH_{os}^L$, and $TH_{os}^X$ to $40^{\circ}$, $65^{\circ}$, and $70^{\circ}$, respectively. 

\begin{algorithm}[!h]
   \caption{Patch Stitching}
   \label{alg:PJ} 
   \begin{algorithmic}[1] 
    \Require
    $\Gamma$: The set of all B{\'e}zier patches; 
    $OV$: The set of all occupied voxels; 
    $TH_{edge}$: distance threshold to determine whether a boundary curve lies near a voxel edge; 
    $TH_{face}$: distance threshold to determine whether a boundary curve lies near a voxel face; 
    $TH_{os}$: threshold for orientation similarity between two boundary curves; 
    $TH_{face}^L$: relaxed $TH_{face}$; 
    $TH_{os}^L$: relaxed $TH_{os}$; 
    $TH_{os}^X$: further relaxed $TH_{os}$.
    \State Initialize $P$ as an empty list  \Comment{control-point pool}
    \State Initialize $I$ as an all-zero array  \Comment{pool indices of the 16 control points for each patch}
    \State Initialize $paired$ as an all-\texttt{False} array  \Comment{statuses of all BCPGs}
    \State $D$ \gets DistancesToVoxelFaces($\Gamma$, $OV$) \Comment{distances of each boundary curve to its host voxel's six faces}
    \State ApplyBasicStitchingRule1($P$, $I$, $paired$, $D$, $TH_{face}$, $TH_{os}^X$)
    \State ApplyBasicStitchingRule2($P$, $I$, $paired$, $D$, $TH_{edge}$)
    \State ApplyBasicStitchingRule3($P$, $I$, $paired$, $D$, $TH_{face}$, $TH_{os}$)
    \State ApplyBasicStitchingRule3($P$, $I$, $paired$, $D$, $TH_{face}$, $TH_{os}^L$)
    \State ApplyBasicStitchingRule1($P$, $I$, $paired$, $D$, $TH_{face}^L$, $TH_{os}^X$)
    \State ApplySupplementaryStitchingRule($P$, $I$, $paired$)
    \State ApplyHoleClosingPatchInsertion($P$, $I$, $paired$)
    \State \Return $P$, $I$
   \end{algorithmic}
\end{algorithm}

\begin{table}[ht]
  \caption{Robustness test of our rule-based conversion module on all objects at different voxel sizes. A \textcolor{green}{\ding{51}} indicates success. A \textcolor{red}{\ding{56}} indicates failure (i.e., some BCPGs remain unpaired). A dash indicates a voxel size that is unsuitable for the conversion process (see the failure cases in Section 5.5).} 
  \label{table9}
  \begin{tabular}{l|ccccccc}
    \hline
    & 0.1& 0.08&0.06&0.05&0.04&0.03&0.02 \\
    \hline
    bob	& \textcolor{green}{\ding{51}} & \textcolor{green}{\ding{51}} & \textcolor{green}{\ding{51}} & \textcolor{green}{\ding{51}} & \textcolor{green}{\ding{51}} & \textcolor{green}{\ding{51}} & \textcolor{green}{\ding{51}} \\
    figurine	& - & - & \textcolor{green}{\ding{51}} & \textcolor{green}{\ding{51}} & \textcolor{green}{\ding{51}} & \textcolor{green}{\ding{51}} & \textcolor{green}{\ding{51}} \\
    girl & - & - & - & - & \textcolor{green}{\ding{51}} & \textcolor{green}{\ding{51}} & \textcolor{green}{\ding{51}} \\
    mask & - & - & - & - & - & \textcolor{green}{\ding{51}} & \textcolor{green}{\ding{51}} \\
    r-horse & - & - & - & - & - & - & \textcolor{green}{\ding{51}} \\
    rock & \textcolor{green}{\ding{51}}	& \textcolor{green}{\ding{51}} & \textcolor{green}{\ding{51}} & \textcolor{green}{\ding{51}} & \textcolor{green}{\ding{51}} & \textcolor{green}{\ding{51}} & \textcolor{green}{\ding{51}} \\
    spot & \textcolor{green}{\ding{51}}	& \textcolor{green}{\ding{51}} & \textcolor{green}{\ding{51}} & \textcolor{green}{\ding{51}} & \textcolor{green}{\ding{51}} & \textcolor{red}{\ding{56}} & \textcolor{green}{\ding{51}} \\
    \hline
    block	& \textcolor{green}{\ding{51}} & \textcolor{green}{\ding{51}} & \textcolor{green}{\ding{51}} & \textcolor{green}{\ding{51}} & \textcolor{green}{\ding{51}} & \textcolor{green}{\ding{51}} & \textcolor{green}{\ding{51}} \\
    knot100K & - & - & - & - & \textcolor{green}{\ding{51}} & \textcolor{green}{\ding{51}} & \textcolor{green}{\ding{51}} \\
    sculpt & \textcolor{green}{\ding{51}}	& \textcolor{green}{\ding{51}} & \textcolor{green}{\ding{51}} & \textcolor{green}{\ding{51}} & \textcolor{green}{\ding{51}} & \textcolor{green}{\ding{51}} & \textcolor{red}{\ding{56}} \\
    \hline
\end{tabular}
\end{table}

\begin{table}[ht]
  \caption{Robustness test of our rule-based conversion module on the object \texttt{block} at different rotation angles $(R_x, R_y, R_z)$, in degrees, and at different voxel sizes. Notation follows that of Table 9.} 
  \label{table10}
  \begin{tabular}{l|ccccccc}
    \hline
    & 0.1& 0.08&0.06&0.05&0.04&0.03&0.02 \\
    \hline
    (0, 0, 0)	& \textcolor{green}{\ding{51}} & \textcolor{green}{\ding{51}} & \textcolor{green}{\ding{51}} & \textcolor{green}{\ding{51}} & \textcolor{green}{\ding{51}} & \textcolor{green}{\ding{51}} & \textcolor{green}{\ding{51}} \\
    (42, 263, 158) & \textcolor{green}{\ding{51}} & \textcolor{green}{\ding{51}} & \textcolor{green}{\ding{51}} & \textcolor{green}{\ding{51}} & \textcolor{green}{\ding{51}} & \textcolor{green}{\ding{51}} & \textcolor{green}{\ding{51}} \\
    (117, 35, 294) & \textcolor{green}{\ding{51}}	& \textcolor{green}{\ding{51}} & \textcolor{green}{\ding{51}} & \textcolor{green}{\ding{51}} & \textcolor{green}{\ding{51}} & \textcolor{red}{\ding{56}} & \textcolor{red}{\ding{56}} \\
    \hline
\end{tabular}
\end{table}

\subsection{Robustness Tests}
We conduct two robustness tests of our rule-based conversion module, in which a successful conversion is defined as full stitching of all BCPGs across every patch, i.e., every BCPG is either paired or collapsed. In the first test, the stage-1 coarse mesh of each object is used as input. In the second test, we feed the ground-truth mesh of the sharp-edged, axis-aligned object \texttt{block} to the conversion module and apply rotations about all three coordinate axes. Results for both tests are summarized in Tables 9 and 10, respectively. 

Tables 9 and 10 contain 70 applicable configurations (excluding voxel sizes unsuitable for the conversion); only four configurations fail, yielding a $94.3\%$ success rate. These four failures originate from the patch culling step, which removes all patches with connectivity below 3 (see Appendix A.3). If a patch connected to a removed patch has updated connectivity below 3, it is subsequently culled, triggering a local chain removal that can exceed the repair capacity of our hole-closing mechanisms. 

Overall, the conversion is less reliable at smaller voxel sizes, because patch fitting becomes more sensitive to local geometric variations as the voxel size decreases. This sensitivity reduces the consistency between the fitted planes and their neighboring regions, so the corresponding patches are more likely to be culled. Since the success rate drops at small voxel sizes and B{\'e}zier patches already provide a strong local approximation, excessively small voxel sizes are unnecessary for ordinary objects (see Appendix A.6 for recommended values).

\begin{figure}[ht]
  \centering
  \begin{subfigure}{\columnwidth}
    \centering
    \includegraphics[scale=0.8]{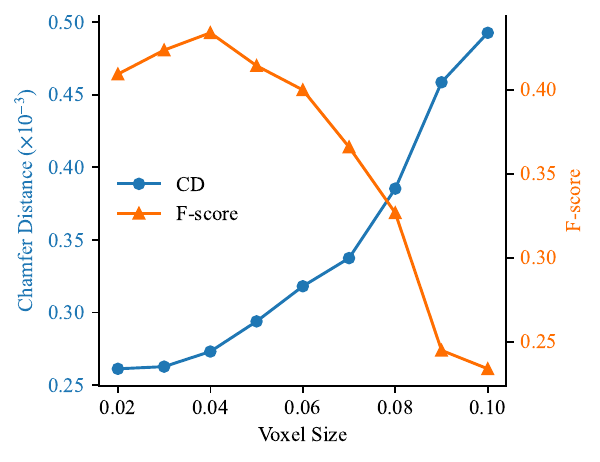}
    \caption{Geometric metrics.}
  \end{subfigure}
  \begin{subfigure}{\columnwidth}
    \centering
    \includegraphics[scale=0.8]{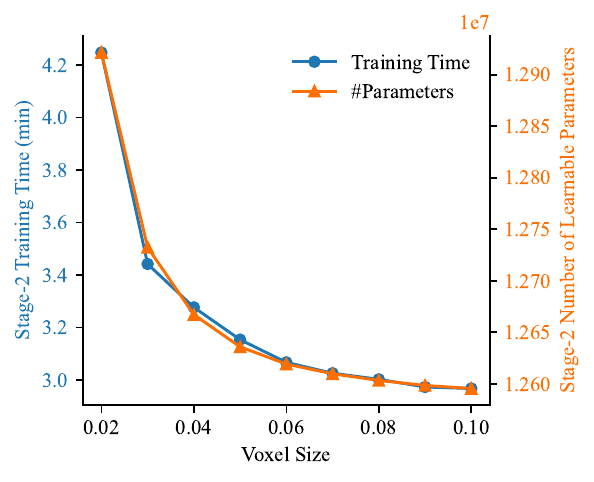} 
    \caption{Computational overhead.}
  \end{subfigure}
  \caption{Geometric metrics and computational overhead at different voxel sizes on the object \texttt{bob}; all other hyperparameters remain unchanged.} 
\end{figure}

\begin{table*}[t]
  \caption{Stage 1 hyperparameter recommendations. Most hyperparameters take the same values as in the first stage of NeRF2Mesh, except that we use a rendering-loss weight of 2.0 and an entropy-loss weight of 0.03, and set the diffuse-only option to \texttt{True} (see the NeRF2Mesh paper for these definitions). The object \texttt{knot100K} contains exceptionally rich geometric details, so we use a very low MC resolution to suppress unnecessary details for patch stitching.} 
  \label{table11}
  \centering
  \begin{tabular}{l|ccccccc|ccc}
    \hline
    &\multicolumn{7}{c|}{Our Dataset}&\multicolumn{3}{c}{Myles Dataset}\\
    &rock&bob&spot&figurine&girl&mask&r-horse&block&sculpt&knot100K \\ 
    \hline
    MC Resolution&128&128&128&128&256&256&270&128&128&70 \\
    Voxel Size&0.06&0.05&0.04&0.03&0.02&0.02&0.02&0.0729&0.07&0.03815 \\
    \hline
\end{tabular}
\end{table*}

\begin{table*}[t]
  \caption{Stage 2 hyperparameter recommendations. $lr_{Color}$ and $lr_{CP}$ indicate the learning rates for the texture image and the B{\'e}zier control-point positions, respectively. $Rand$ denotes whether the random triangulation scheme (Section 3.3) is used. An asterisk indicates that the setting applies to all objects unless otherwise stated. A dash indicates that the default value is used. The $\times$ symbol indicates that the parameter is not applicable. For the object \texttt{rock}, the reconstructed mesh at the default $lr_{CP}$ deviates notably from the ground-truth mesh (Figure 18), so we increase $lr_{CP}$ for it. For the object \texttt{knot100K}, we replace the two normal-based terms in Eq. (4) with Laplacian smoothing and normal consistency while retaining the two area-based terms; this combination yields better reconstruction quality than the formulation in Eq. (4).} 
  \label{table12}
  \centering
  \begin{tabular}{l|l|cccccccccc}
    \hline
    &Object&$lr_{Color}$&$lr_{CP}$&$\lambda_{R}$&$\lambda_{N1}$&$\lambda_{N2}$&$\lambda_{A1}$&$\lambda_{A2}$&$\lambda_{L}$&$\lambda_{N}$&$Rand$ \\ %
    \hline
    \multirow{2}{*}{Our Dataset}&\texttt{*}&0.01&0.0002&2.0&0.01&0.05&0.003&0.003&$\times$&$\times$&\texttt{False} \\
    &rock&-&0.001&-&-&-&-&-&$\times$&$\times$&- \\
    \hline
    \multirow{2}{*}{Myles Dataset}&\texttt{*}&$\times$&0.0002&2.0&0.01&0.3&0.003&0.003&$\times$&$\times$&\texttt{False} \\
    &knot100K&$\times$&-&-&$\times$&$\times$&-&-&0.05&0.04&\texttt{True} \\
    \hline
\end{tabular}
\end{table*}

\begin{table*}[t]
  \caption{Per-object reconstruction performance on our dataset with random triangulation enabled.}
  \label{table13}
  \centering
  \begin{tabular}{l|ccc|cc|ccc}
    \hline
    Object & PSNR$\uparrow$ & SSIM$\uparrow$ & LPIPS$\downarrow$ & CD ($\times 10^{-3}$)$\downarrow$ & F-score$\uparrow$ & AR $>4$ (\%)$\downarrow$ & RR $>4$ (\%)$\downarrow$ & SA $<10^\circ$ (\%)$\downarrow$ \\
    \hline
    bob&39.3625&0.9980&0.0041&0.2935&0.4194&0.7021&1.4297&0.4501 \\
    figurine&38.7696&0.9971&0.0040&0.1078&0.8937&1.4938&2.7722&0.9427 \\
    girl&41.7435&0.9915&0.0106&0.0283&0.9797&0.3199&0.7878&0.1633 \\
    mask&45.5661&0.9959&0.0043&0.0380&0.9962&0.1726&0.3906&0.0921 \\
    r-horse&40.7048&0.9897&0.0089&2.3526&0.2100&0.2648&0.6606&0.1214 \\
    rock&38.3008&0.9679&0.0324&2.4633&0.1344&0.5183&1.2013&0.3110 \\
    spot&36.9543&0.9969&0.0048&0.5355&0.2527&4.0082&6.1767&2.8591 \\
    \hline
\end{tabular}
\end{table*}

\subsection{Hyperparameters}
Recommended hyperparameters for the two training stages are provided in Tables 11 and 12, respectively; these values are used in the experiments presented in Section 5. The topology remains fixed throughout stage-2 optimization. Consequently, unlike Gaussian-based mesh reconstruction methods and ExMesh, our method does not employ any \textit{adaptive density control} strategy. The voxel size, which is specified manually, determines the number of geometric primitives in the second training stage. For objects with thin structures or complex geometries, we recommend using a smaller voxel size. For objects \texttt{block}, \texttt{sculpt}, and \texttt{knot100K}, we tune the voxel size so that our triangle count matches that of FlexiCubes. Figures 17(a) and 17(b) illustrate the effect of varying voxel sizes on geometric metrics and computational overhead, respectively. 

\begin{figure}[ht]
  \centering
  \includegraphics[scale=0.48]{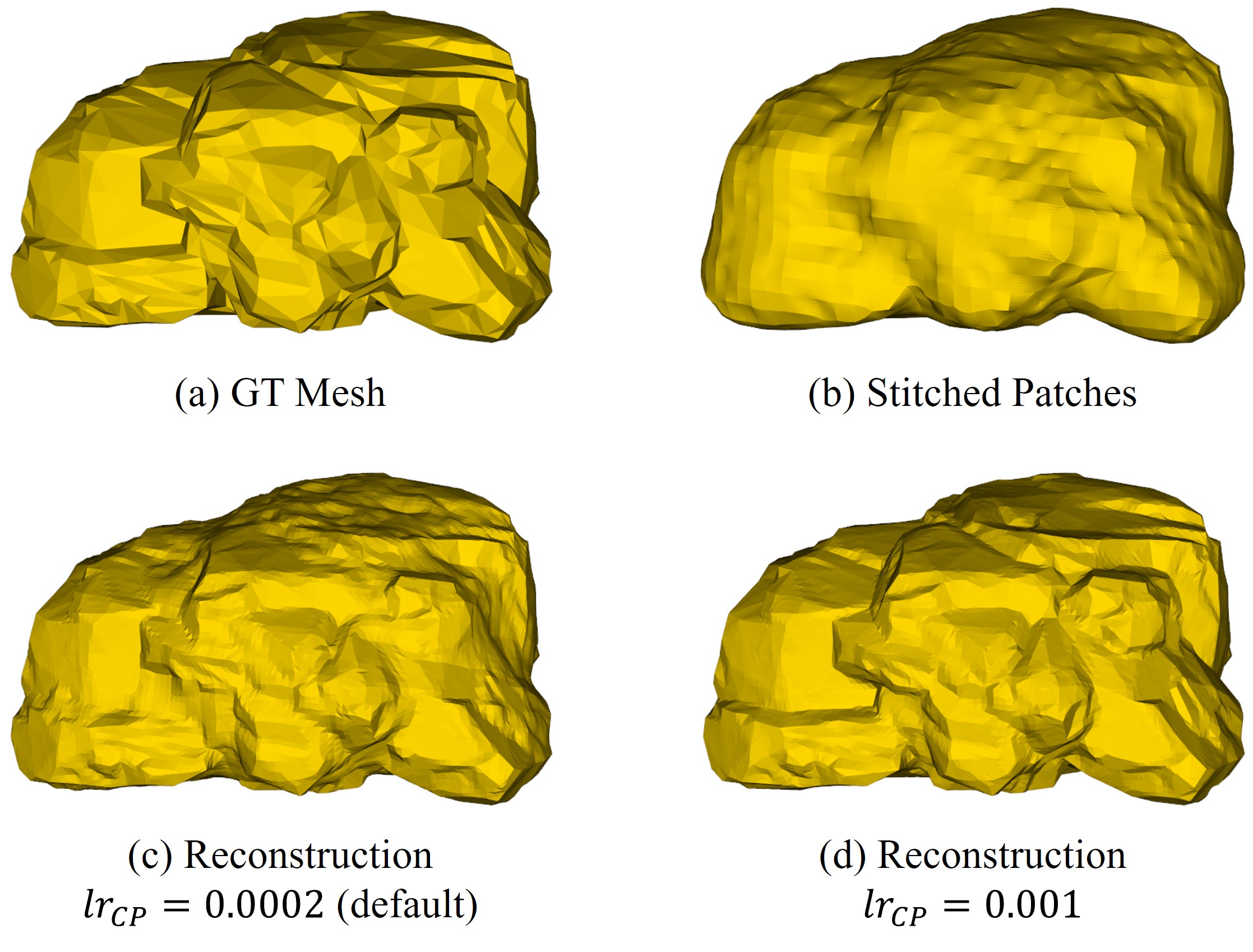} 
  \caption{Reconstructions for the object \texttt{rock} using different values of $lr_{CP}$; using $lr_{CP}=0.001$ yields a reconstruction closer to the ground-truth mesh.} 
\end{figure}

\begin{figure}[ht]
  \centering
  \includegraphics[scale=0.39]{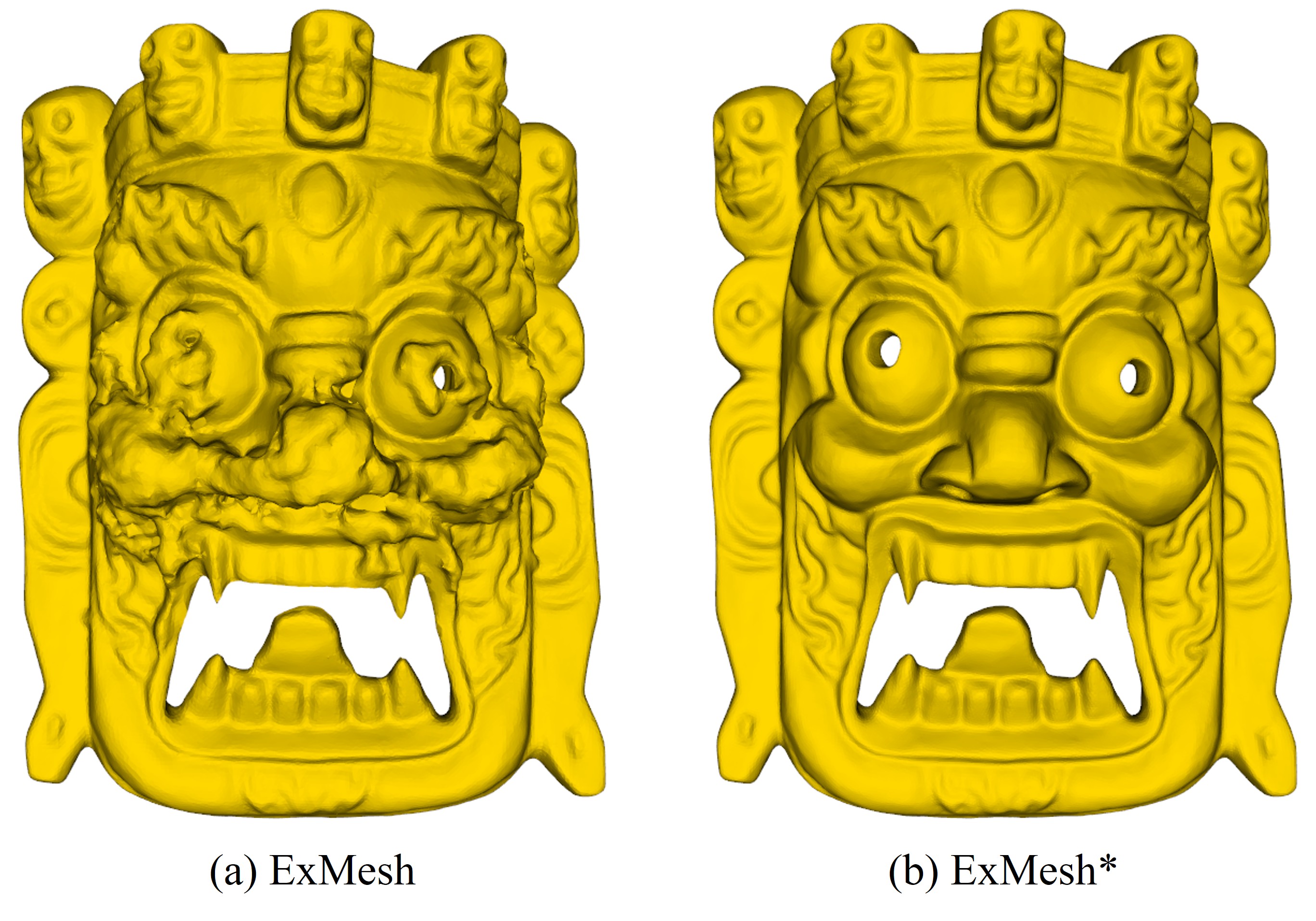} 
  \caption{Visual comparison of the outputs of ExMesh and ExMesh*.} 
\end{figure}

\begin{figure*}[t]
  \centering
  \includegraphics[scale=0.52]{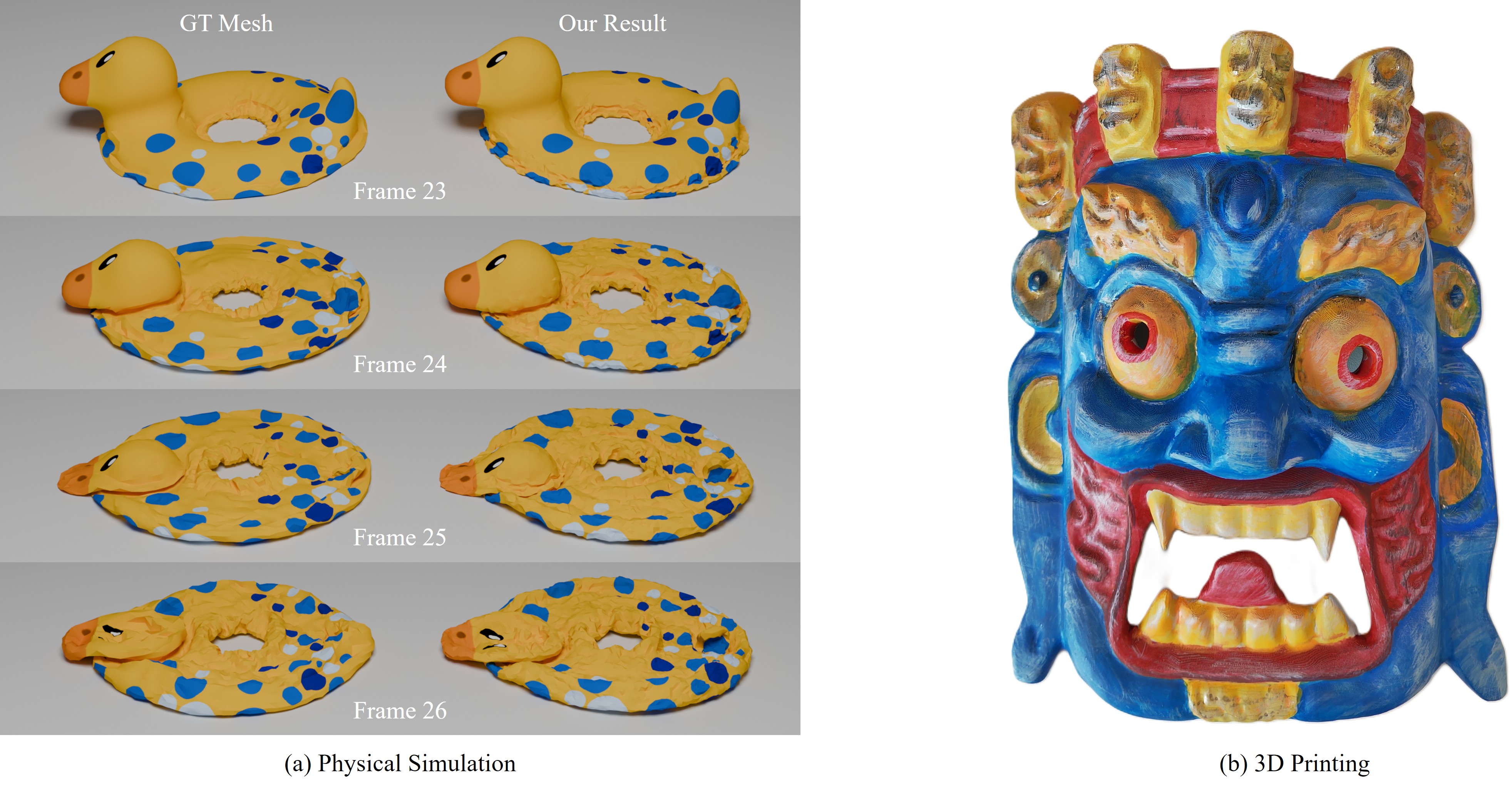} 
  \caption{Two applications. (a) Soft-body simulation of \texttt{bob}; we use the same parameters for both the ground-truth mesh and our reconstruction. (b) 3D printing of our reconstructed \texttt{mask}; current commercial 3D printing equipment has difficulty reproducing complex colors, so we painted it by hand.}
\end{figure*}

\section{Experimental Details}
\subsection{Baselines}
We compare against representative mesh reconstruction methods from the past five years. To demonstrate the advantage of using B{\'e}zier patches as the stage-2 primitive, we additionally evaluate two modified baselines that instead use triangle meshes directly at this stage; these variants are marked with an asterisk. NeRF2Mesh* is nearly identical to NeRF2Mesh, except that the first stage uses our coarse-mesh extraction procedure. ExMesh* is nearly identical to ExMesh, except that (i) the second stage is initialized with our coarse meshes and (ii) ExMesh's depth regularization term is disabled, since it requires additional depth maps for supervision. The original ExMesh implementation initializes stage-2 optimization with the output of PGSR (5k iterations); however, this initialization limits its performance (Figure 19). We therefore adopt ExMesh* as the baseline for comparison in the main text. 

To avoid OOM errors during training, we make the following adaptations while keeping all other hyperparameters at the values reported in their respective papers. For DMTet and NVDiffRec, the batch size is set to 1 and the initial tetrahedral grid resolution is set to 128. For IMLS-Splatting, the voxel resolution is increased by 32 every 4k steps (the original implementation increases it by 64). For GGGS and TopoSurfel, input multi-view images are downsampled by a factor of 2. For TopoSurfel, we also reduce the parameter \texttt{grid\_res\_in\_the\_loop} from its default value of 360 to 200.  

\subsection{Evaluation Metrics}
For a given mesh, we use the PyMeshLab library \cite{pymeshlab} to compute the percentages of boundary edges (BE), non-manifold edges/vertices (NE, NV), and self-intersections (SI). We also compute the number of connected components (CC) using PyMeshLab and compute the Connected-Component Discrepancy ($\Delta\mathrm{CC}$) between the reconstructed mesh and the ground-truth shape as $\Delta\mathrm{CC}=|\mathrm{CC}_{\mathrm{rec}}-\mathrm{CC}_{\mathrm{gt}}|$.

We use the PyVista library \cite{pyvista} to compute the percentages of triangles with aspect ratio greater than 4 (AR $>4$), radius ratio greater than 4 (RR $>4$), and smallest angle below $10^\circ$ (SA $<10^\circ$). 

We compute the CD and F-score between the reconstructed mesh and the ground-truth mesh using the NVIDIA Kaolin library \cite{Kaolin}.

We compute peak signal-to-noise ratio (PSNR), structural similarity index measure (SSIM), and learned perceptual image patch similarity (LPIPS) between the rendered images and the ground-truth images using the official 3DGS \cite{3DGS} implementation.

\subsection{Per-Object Results}
As described in Section 3.3, we adopt the fixed-diagonal triangulation scheme as our default configuration; per-object results under random triangulation are reported in Table 13. Table 14 reports per-object comparisons across all baselines on our dataset, covering topological metrics (BE, NE, NV, SI, $\Delta\mathrm{CC}$), geometric accuracy (CD, F-score), rendering quality (PSNR, SSIM, LPIPS), and training time (measured in minutes). Table 15 reports per-object ablation results. 

\section{Applications}
\subsection{Physical Simulation}
The watertight meshes produced by our method can be directly imported into mainstream 3D content-creation tools such as Blender for physical simulation, without additional mesh-repair preprocessing. We compare the soft-body simulation driven by the ground-truth mesh with that driven by our reconstruction under identical settings (Figure 20(a)). Although different triangle counts lead to different per-frame deformation details, the entire simulation sequence remains stable, with no solver crashes, interpenetration artifacts, or numerical divergence. 

\subsection{3D Printing}
Combining multi-view 3D reconstruction with 3D printing enables the fabrication of digital replicas. Because our reconstructions are watertight, they can be printed directly without mesh repair. We show one fabricated result in Figure 20(b).

\begin{table*}[t]
  \caption{Per-object comparison on our dataset. NE is zero for all methods and is therefore omitted. OOM denotes a CUDA out-of-memory failure.} 
  \label{table14}
  \centering
  \footnotesize 
  \begin{tabular}{l|ccccccc|ccccccc}
    \hline
    &\multicolumn{7}{c|}{BE (\%)$\downarrow$}&\multicolumn{7}{c}{NV (\%)$\downarrow$}\\ 
    &bob&figurine&girl&mask&r-horse&rock&spot&bob&figurine&girl&mask&r-horse&rock&spot \\ 
    \hline
    2DGS (30k)&0.6888&0.0004&0.0934&1.2320&0&1.8241&0&0.0106&0&0&0.0216&0&0.0088&0 \\
    PGSR (30k)&0.3959&1.0828&0.8293&2.9651&3.7405&OOM&0.3637&0.0029&0.0141&0.0074&0.0420&0.0437&OOM&0.0019 \\
    GGGS (30k)&0&0&0.0003&0.0000&0&0.0113&0&0&0&0&0&0&0.0006&0 \\
    DMTet (15k)&0&0&0&0&0&0&0&0&0&0&0&0&0&0 \\
    NVDiffRec (15k+15k)&0&0&0&0&0&0&0&0&0&0&0&0&0&0 \\
    NeRF2Mesh (30k+30k)&8.8066&3.9829&3.0810&0.2024&0.0697&0.6737&8.7066&0&0&0&0&0&0&0 \\
    NeRF2Mesh* (30k+30k)&0&0&0.3168&0.1788&0.1697&0.0089&0&0&0&0&0&0&0&0 \\
    IMLS-Splatting (30k+20k)&0&0&0&0&0&0&0&0&0&0&0&0&0&0 \\
    MILo (8k+10k)&0&0.0004&0.0013&0.0151&0.0050&0.0085&0.0005&0&0&0&0.0010&0&0.0003&0 \\
    ExMesh* (3k+10k)&0&0&0.0190&0&0&0&0&0&0&0&0&0&0&0 \\
    TopoSurfel (15k+10k)&3.1237&4.6861&5.5749&3.9700&7.5420&OOM&3.9091&0.0221&0.0230&0.0431&0.0235&0.0551&OOM&0.0279 \\
    VoxWeave (ours, 3k+12k)&0&0&0&0&0&0&0&0&0&0&0&0&0&0\\
    \hline
    \hline
    &\multicolumn{7}{c|}{SI (\%)$\downarrow$}&\multicolumn{7}{c}{$\Delta\mathrm{CC}$$\downarrow$}\\ 
    &bob&figurine&girl&mask&r-horse&rock&spot&bob&figurine&girl&mask&r-horse&rock&spot \\ 
    \hline
    2DGS (30k)&0&0&0&0&0&0&0&24&0&26&49&1&49&0 \\
    PGSR (30k)&0&0&0&0&0&OOM&0&0&0&0&0&0&OOM&0 \\
    GGGS (30k)&0&0&0&0&0&0&0&0&0&0&0&0&0&0 \\
    DMTet (15k)&0&0&0&0&0&0&0&47&14&21&5&0&262&29 \\
    NVDiffRec (15k+15k)&19.2219&8.0483&5.3010&5.8637&6.1573&7.9255&14.0374&47&14&21&5&0&262&29 \\
    NeRF2Mesh (30k+30k)&22.3379&7.0032&11.0876&17.4404&14.6331&6.0651&13.1378&167&74&27&30&11&11&197 \\
    NeRF2Mesh* (30k+30k)&17.0755&1.5376&4.4725&11.5543&1.4430&1.7646&4.6115&0&0&29&20&28&0&0 \\
    IMLS-Splatting (30k+20k)&0&0&0&0&0&0&0&0&1&3&87&17&0&4 \\
    MILo (8k+10k)&0&0&0&0&0&0&0&15&18&8&38&114&99&2 \\
    ExMesh* (3k+10k)&0&0&0&0&0&0&0&0&0&5&0&0&0&0 \\
    TopoSurfel (15k+10k)&0&0&0&0&0&OOM&0&0&0&0&0&0&OOM&0 \\
    VoxWeave (ours, 3k+12k)&0&0&0&0&0&0&0&0&0&0&0&0&0&0 \\
    \hline
    \hline
    &\multicolumn{7}{c|}{CD ($\times 10^{-3}$)$\downarrow$}&\multicolumn{7}{c}{F-score$\uparrow$} \\ 
    &bob&figurine&girl&mask&r-horse&rock&spot&bob&figurine&girl&mask&r-horse&rock&spot \\ 
    \hline
    2DGS (30k)&0.6530&\cellcolor{my2}0.0797&9.4099&1879.54&\cellcolor{my3}2.1308&1124.63&\cellcolor{my3}0.5043&0.3761&\cellcolor{my3}0.8901&\cellcolor{my3}0.9413&0.2301&0.2383&0.0141&0.2397 \\
    PGSR (30k)&6.0962&7.5250&10.6657&9.3198&25.1391&OOM&7.2431&0.2419&0.5991&0.3806&0.5789&0.0577&OOM&0.1359 \\
    GGGS (30k)&0.4520&0.2325&0.2045&0.1929&2.3730&5.5630&0.8700&0.2505&0.6837&0.8551&0.8512&0.1509&0.0507&0.1076 \\
    DMTet (15k)&8.3909&0.2692&0.2735&0.1608&2.2241&7.2846&1.0831&0.1530&0.7032&0.2872&0.6835&0.2528&\cellcolor{my3}0.1413&0.2157 \\
    NVDiffRec (15k+15k)&8.5748&0.2644&0.2684&0.1587&2.2191&7.2663&1.0762&0.1562&0.7085&0.2926&0.6866&0.2526&\cellcolor{my1}0.1462&0.2227 \\
    NeRF2Mesh (30k+30k)&5.4081&1.6349&1.6488&0.1046&2.1668&\cellcolor{my1}2.2652&7.0454&0.2548&0.7523&0.7185&0.9014&\cellcolor{my1}0.3118&\cellcolor{my2}0.1457&0.2183 \\
    NeRF2Mesh* (30k+30k)&\cellcolor{my3}0.2789&0.1698&0.1663&5.4729&2.1889&\cellcolor{my3}2.4381&\cellcolor{my1}0.4107&\cellcolor{my2}0.4231&0.8466&0.5329&0.7054&\cellcolor{my2}0.2816&0.1070&\cellcolor{my1}0.3992 \\
    IMLS-Splatting (30k+20k)&1.3382&0.8948&0.7045&0.6216&\cellcolor{my1}1.9976&3.0161&1.6903&0.2484&0.6443&0.7306&0.7486&0.2521&0.0500&0.1500 \\
    MILo (8k+10k)&\cellcolor{my2}0.2679&\cellcolor{my1}0.0744&\cellcolor{my1}0.0215&\cellcolor{my3}0.0463&\cellcolor{my2}2.1030&6.0686&\cellcolor{my2}0.4892&0.3929&\cellcolor{my1}0.9000&\cellcolor{my1}0.9988&\cellcolor{my3}0.9902&\cellcolor{my3}0.2640&0.0950&\cellcolor{my3}0.2596 \\
    ExMesh* (3k+10k)&\cellcolor{my1}0.2483&0.1702&\cellcolor{my3}0.0409&\cellcolor{my2}0.0402&2.2613&3.0388&0.5582&\cellcolor{my1}0.4343&0.8696&0.9394&\cellcolor{my2}0.9951&0.2188&0.0366&0.2272 \\
    TopoSurfel (15k+10k)&14.4640&19.6640&16.9090&10.1368&41.5510&OOM&17.5895&0.1080&0.3942&0.4132&0.6595&0.0363&OOM&0.0581 \\
    VoxWeave (ours, 3k+12k)&0.2938&\cellcolor{my3}0.1046&\cellcolor{my2}0.0275&\cellcolor{my1}0.0377&2.3553&\cellcolor{my2}2.4366&0.5327&\cellcolor{my3}0.4143&\cellcolor{my2}0.8957&\cellcolor{my2}0.9817&\cellcolor{my1}0.9965&0.2091&0.1365&\cellcolor{my2}0.2611 \\
    \hline
    \hline
    &\multicolumn{7}{c|}{PSNR$\uparrow$}&\multicolumn{7}{c}{SSIM$\uparrow$} \\ 
    &bob&figurine&girl&mask&r-horse&rock&spot&bob&figurine&girl&mask&r-horse&rock&spot \\
    \hline
    2DGS (30k)&33.7655&38.8585&\cellcolor{my3}39.4087&36.0773&\cellcolor{my2}41.7900&34.3451&\cellcolor{my2}40.1654&0.9960&\cellcolor{my3}0.9966&0.9804&0.9699&\cellcolor{my3}0.9908&0.9303&\cellcolor{my2}0.9982 \\
    PGSR (30k)&24.7781&25.4241&27.4916&31.6830&28.2780&OOM&23.7984&0.9773&0.9676&0.9464&0.9424&0.9531&OOM&0.9693 \\
    GGGS (30k)&32.7396&33.8668&38.7586&\cellcolor{my3}42.8365&\cellcolor{my3}41.4804&\cellcolor{my1}40.9908&35.2742&0.9906&0.9911&\cellcolor{my2}0.9911&\cellcolor{my3}0.9927&\cellcolor{my1}0.9933&\cellcolor{my1}0.9854&0.9938 \\
    DMTet (15k)&31.3573&35.6353&37.3485&40.5512&38.4650&\cellcolor{my3}37.7594&35.2394&0.9573&0.9950&0.9830&0.9896&0.9879&\cellcolor{my3}0.9655&0.9959 \\
    NVDiffRec (15k+15k)&31.9259&35.5765&37.7494&39.9986&38.4809&37.0814&35.0235&0.9643&0.9934&0.9838&0.9854&0.9858&0.9562&0.9928 \\
    NeRF2Mesh (30k+30k)&37.3646&\cellcolor{my1}40.3818&37.6022&35.4352&35.8373&34.0634&39.4967&0.9948&0.9934&0.9809&0.9742&0.9866&0.9314&0.9937 \\
    NeRF2Mesh* (30k+30k)&\cellcolor{my3}37.8887&\cellcolor{my3}39.5237&37.1095&34.4717&35.9447&33.2262&\cellcolor{my3}39.8904&0.9952&0.9923&0.9782&0.9649&0.9866&0.9161&0.9939 \\
    IMLS-Splatting (30k+20k)&35.9798&36.4955&38.0640&39.3411&39.7803&35.4949&35.2960&0.9968&0.9956&0.9812&0.9794&0.9869&0.9381&0.9962 \\
    MILo (8k+10k)&\cellcolor{my2}38.7088&\cellcolor{my2}40.1000&\cellcolor{my2}40.6291&40.4195&\cellcolor{my1}42.3513&35.7596&\cellcolor{my1}40.4946&\cellcolor{my2}0.9971&\cellcolor{my2}0.9971&0.9839&0.9799&\cellcolor{my2}0.9909&0.9359&\cellcolor{my1}0.9984 \\
    ExMesh* (3k+10k)&37.1615&34.2347&38.1639&\cellcolor{my2}44.7175&37.7369&29.4993&31.4673&\cellcolor{my3}0.9970&0.9928&\cellcolor{my3}0.9853&\cellcolor{my2}0.9947&0.9834&0.8479&0.9914 \\
    TopoSurfel (15k+10k)&20.1154&19.9234&24.2230&31.3694&24.2092&OOM&18.9179&0.9479&0.9363&0.9293&0.9478&0.9352&OOM&0.9314 \\
    VoxWeave (ours, 3k+12k)&\cellcolor{my1}39.5415&39.0589&\cellcolor{my1}41.7325&\cellcolor{my1}45.5581&40.6804&\cellcolor{my2}38.3006&37.2231&\cellcolor{my1}0.9980&\cellcolor{my1}0.9973&\cellcolor{my1}0.9916&\cellcolor{my1}0.9959&0.9896&\cellcolor{my2}0.9680&\cellcolor{my3}0.9971 \\
    \hline
    FastGS (30k, NVS)&24.8321&37.2189&38.7478&38.8066&40.5127&35.2968&38.2605&0.9834&0.9933&0.9778&0.9706&0.9875&0.9296&0.9969 \\
    \hline
    \hline
    &\multicolumn{7}{c|}{LPIPS$\downarrow$}&\multicolumn{7}{c}{Training Time (min)$\downarrow$} \\
    &bob&figurine&girl&mask&r-horse&rock&spot&bob&figurine&girl&mask&r-horse&rock&spot \\
    \hline
    2DGS (30k)&0.0081&0.0107&0.0441&0.0541&0.0145&0.1110&0.0070&\cellcolor{my3}11.91&\cellcolor{my2}11.93&\cellcolor{my2}11.52&\cellcolor{my2}12.88&\cellcolor{my2}11.40&\cellcolor{my3}13.85&\cellcolor{my3}12.34 \\
    PGSR (30k)&0.0469&0.0415&0.0621&0.0584&0.0472&OOM&0.0484&38.08&45.02&51.35&58.63&53.57&OOM&45.10 \\
    GGGS (30k)&0.0153&0.0103&\cellcolor{my1}0.0101&\cellcolor{my3}0.0089&\cellcolor{my1}0.0078&\cellcolor{my1}0.0190&0.0121&74.84&80.56&75.66&86.93&164.41&94.88&151.93 \\
    DMTet (15k)&0.0438&\cellcolor{my3}0.0054&0.0279&0.0113&\cellcolor{my3}0.0117&\cellcolor{my3}0.0437&\cellcolor{my3}0.0060&61.55&61.73&62.05&61.25&63.16&60.54&61.59 \\
    NVDiffRec (15k+15k)&0.0404&0.0092&0.0254&0.0195&0.0169&0.0609&0.0256&99.87&99.71&100.18&99.21&101.14&98.65&99.55 \\
    NeRF2Mesh (30k+30k)&0.0129&0.0160&0.0285&0.0295&0.0174&0.0731&0.0194&34.93&30.57&30.26&30.93&25.93&34.33&32.64 \\
    NeRF2Mesh* (30k+30k)&0.0105&0.0179&0.0317&0.0399&0.0184&0.0879&0.0185&29.86&27.76&27.67&29.47&23.03&32.01&28.04 \\
    IMLS-Splatting (30k+20k)&\cellcolor{my1}0.0035&\cellcolor{my2}0.0049&0.0339&0.0311&0.0171&0.0912&\cellcolor{my2}0.0048&16.60&16.21&15.83&\cellcolor{my3}16.88&13.52&18.35&16.38 \\
    MILo (8k+10k)&\cellcolor{my3}0.0077&0.0113&0.0381&0.0439&0.0198&0.1150&0.0082&52.83&58.81&63.25&60.79&58.73&59.03&53.25 \\
    ExMesh* (3k+10k)&0.0117&0.0122&\cellcolor{my3}0.0159&\cellcolor{my2}0.0057&0.0154&0.1181&0.0205&\cellcolor{my2}11.75&\cellcolor{my3}13.95&\cellcolor{my3}15.81&30.57&\cellcolor{my3}12.27&\cellcolor{my2}11.32&\cellcolor{my2}11.84 \\
    TopoSurfel (15k+10k)&0.1031&0.0753&0.0746&0.0510&0.0723&OOM&0.0930&80.53&87.86&100.36&95.69&99.00&OOM&90.67 \\
    VoxWeave (ours, 3k+12k)&\cellcolor{my2}0.0041&\cellcolor{my1}0.0037&\cellcolor{my2}0.0105&\cellcolor{my1}0.0043&\cellcolor{my2}0.0089&\cellcolor{my2}0.0323&\cellcolor{my1}0.0045&\cellcolor{my1}3.86&\cellcolor{my1}4.30&\cellcolor{my1}4.99&\cellcolor{my1}5.59&\cellcolor{my1}4.35&\cellcolor{my1}3.86&\cellcolor{my1}3.99 \\
    \hline
    FastGS (30k, NVS)&0.0280&0.0220&0.0521&0.0591&0.0252&0.1180&0.0129&\cellcolor{gray!20}2.13&\cellcolor{gray!20}2.18&\cellcolor{gray!20}2.19&\cellcolor{gray!20}2.26&\cellcolor{gray!20}2.23&\cellcolor{gray!20}2.48&\cellcolor{gray!20}2.13 \\
    \hline
\end{tabular}
\end{table*}

\begin{table*}[t]
  \caption{Per-object ablation results on our dataset. The values of BE, NE, NV, and $\Delta\mathrm{CC}$ are zero for all ablations and are therefore omitted.}
  \label{table15}
  \centering
  \small 
  \begin{tabular}{l|l|ccc|cc|c|ccc}
    \hline
    Object & Ablation & PSNR$\uparrow$ & SSIM$\uparrow$ & LPIPS$\downarrow$ & CD ($\times 10^{-3}$)$\downarrow$ & F-score$\uparrow$ & SI (\%)$\downarrow$ & AR $>4$ (\%)$\downarrow$ & RR $>4$ (\%)$\downarrow$ & SA $<10^\circ$ (\%)$\downarrow$ \\
    \hline
    \multirow{8}{*}{figurine}&A. w/o A2&38.9307&0.9972&0.0040&0.1090&0.8891&0&6.6236&8.1148&5.7865 \\
    &B. w/o A1&38.3498&0.9969&0.0044&0.1184&0.8815&0&22.2961&24.5694&20.5103 \\
    &C. w/o A1, A2&38.3611&0.9969&0.0045&0.1229&0.8768&0.0180&23.8406&26.2170&21.8925 \\
    &D. w/o N2&38.2928&0.9969&0.0046&0.1024&0.8926&1.2320&1.7179&2.9533&1.0277 \\
    &E. w/o N1&38.8880&0.9972&0.0038&0.1055&0.8934&0&1.2792&2.2854&0.8173 \\
    &F. w/o N1, N2&36.9364&0.9960&0.0062&0.1060&0.8803&17.8377&1.7059&3.6788&0.6842 \\
    &G. w/o All&36.6343&0.9957&0.0076&0.1212&0.8639&73.7058&17.4205&21.4143&13.8979 \\
    &H. Full Model&39.0589&0.9973&0.0037&0.1046&0.8957&0&1.1642&2.1206&0.7667 \\
    \hline
    \multirow{8}{*}{girl}&A. w/o A2&41.7384&0.9915&0.0108&0.0281&0.9833&0&0.9363&1.6414&0.6693 \\
    &B. w/o A1&41.5646&0.9910&0.0112&0.0299&0.9797&0.0018&10.9140&12.7415&9.7463 \\
    &C. w/o A1, A2&41.6581&0.9911&0.0112&0.0289&0.9827&0.0179&11.0580&13.1343&9.7419 \\
    &D. w/o N2&42.2147&0.9922&0.0100&0.0265&0.9851&0.8469&0.4040&0.9623&0.1821 \\
    &E. w/o N1&41.7775&0.9916&0.0105&0.0279&0.9809&0&0.3149&0.6948&0.1673 \\
    &F. w/o N1, N2&41.2560&0.9908&0.0115&0.0292&0.9857&14.0500&0.7100&2.0284&0.1937 \\
    &G. w/o All&40.6357&0.9894&0.0150&0.0339&0.9837&62.1930&13.1982&16.9619&10.2197 \\
    &H. Full Model&41.7325&0.9916&0.0105&0.0275&0.9817&0&0.3006&0.6858&0.1606 \\
    \hline
    \multirow{8}{*}{mask}&A. w/o A2&45.4979&0.9959&0.0044&0.0385&0.9966&0.0016&0.2430&0.4912&0.1457 \\
    &B. w/o A1&45.3123&0.9956&0.0048&0.0412&0.9953&0&8.2852&9.3807&7.5631 \\
    &C. w/o A1, A2&45.3031&0.9956&0.0048&0.0410&0.9958&0.0112&7.9603&9.1992&7.1597 \\
    &D. w/o N2&45.9178&0.9961&0.0042&0.0378&0.9958&0.4386&0.1976&0.4652&0.0861 \\
    &E. w/o N1&45.5793&0.9959&0.0044&0.0381&0.9958&0&0.1680&0.3883&0.0842 \\
    &F. w/o N1, N2&45.5983&0.9957&0.0046&0.0384&0.9958&6.1036&0.3475&1.0022&0.1009 \\
    &G. w/o All&45.0592&0.9950&0.0055&0.0425&0.9953&36.2060&8.9644&11.4064&6.9217 \\
    &H. Full Model&45.5581&0.9959&0.0043&0.0378&0.9965&0&0.1466&0.3488&0.0779 \\
    \hline
    \multirow{8}{*}{r-horse}&A. w/o A2&40.9962&0.9900&0.0084&2.3666&0.2102&0&0.4143&0.8092&0.2736 \\
    &B. w/o A1&40.7451&0.9898&0.0090&2.3809&0.2003&0&7.8918&9.6422&6.8494 \\
    &C. w/o A1, A2&40.9967&0.9901&0.0085&2.3829&0.2079&0.0361&7.6279&9.7020&6.3683 \\
    &D. w/o N2&41.5542&0.9904&0.0082&2.3527&0.2080&0.3501&0.2656&0.7019&0.1108 \\
    &E. w/o N1&40.6711&0.9896&0.0090&2.3518&0.2077&0&0.2181&0.6034&0.1047 \\
    &F. w/o N1, N2&40.8202&0.9892&0.0098&2.3624&0.2019&9.7169&0.4873&1.5578&0.1126 \\
    &G. w/o All&41.3287&0.9909&0.0086&2.3864&0.1993&64.0956&11.7954&15.7325&8.7555 \\
    &H. Full Model&40.6804&0.9896&0.0089&2.3553&0.2091&0&0.2296&0.5489&0.1275 \\
    \hline
    \multirow{8}{*}{rock}&A. w/o A2&38.3946&0.9682&0.0323&2.4587&0.1355&0.0133&0.6937&1.3927&0.4545 \\
    &B. w/o A1&38.3490&0.9677&0.0336&2.4162&0.1577&0&3.3620&4.7387&2.5753 \\
    &C. w/o A1, A2&38.3254&0.9674&0.0340&2.4310&0.1595&0&3.8750&5.5254&3.0883 \\
    &D. w/o N2&38.5860&0.9695&0.0308&2.4580&0.1331&2.7003&0.7867&1.6558&0.3880 \\
    &E. w/o N1&38.3864&0.9684&0.0319&2.4465&0.1340&0&0.5502&1.0711&0.3216 \\
    &F. w/o N1, N2&38.3870&0.9679&0.0329&2.4595&0.1291&20.3211&1.5521&3.5295&0.5581 \\
    &G. w/o All&37.9341&0.9630&0.0412&2.4655&0.1419&48.3814&10.3971&13.4295&7.8988 \\
    &H. Full Model&38.3006&0.9680&0.0323&2.4366&0.1365&0&0.5103&0.9993&0.2977 \\
    \hline
    \multirow{8}{*}{spot}&A. w/o A2&37.2088&0.9971&0.0044&0.5410&0.2597&0&10.5685&12.3863&9.3281 \\
    &B. w/o A1&36.7511&0.9968&0.0050&0.5516&0.2661&0&25.5289&27.7851&23.6362 \\
    &C. w/o A1, A2&36.7560&0.9969&0.0049&0.5606&0.2602&0&27.8088&30.3208&25.6988 \\
    &D. w/o N2&37.4828&0.9973&0.0046&0.5321&0.2552&0.5134&4.0630&6.0379&2.8646 \\
    &E. w/o N1&37.4872&0.9972&0.0043&0.5326&0.2579&0.0512&3.7597&5.5903&2.6599 \\
    &F. w/o N1, N2&37.5461&0.9972&0.0053&0.5422&0.2453&12.5909&2.3896&4.4978&1.1199 \\
    &G. w/o All&36.8972&0.9969&0.0073&0.5585&0.2615&65.7167&19.2006&23.1905&15.7331 \\
    &H. Full Model&37.2231&0.9971&0.0045&0.5327&0.2611&0&3.9424&5.7510&2.8116 \\
    \hline
\end{tabular}
\end{table*}

\end{document}